\pdfoutput=1

\documentclass[10pt]{article}

\usepackage[top=0.80in,bottom=0.82in,left=0.85in,right=0.85in]{geometry}
\usepackage[T1]{fontenc}
\usepackage{mathpazo}
\usepackage{tgpagella}
\usepackage[scale=0.90]{tgheros}
\usepackage[scaled=0.92]{inconsolata}
\usepackage{microtype}
\usepackage{graphicx}
\usepackage{subcaption}
\usepackage{booktabs}
\usepackage{tabularx}
\newcolumntype{Y}{>{\centering\arraybackslash}X}
\newcolumntype{L}{>{\raggedright\arraybackslash}X}
\newcolumntype{R}{>{\raggedleft\arraybackslash}X}
\usepackage{float}
\usepackage[round]{natbib}
\usepackage{fancyhdr}
\usepackage{xcolor}
\usepackage{tikz}
\usepackage{colortbl}
\definecolor{oursrow}{HTML}{F2F2F2}
\definecolor{linkblue}{HTML}{1A4D8F}
\definecolor{preprintfill}{HTML}{F5F6F8}
\definecolor{preprintborder}{HTML}{E5E7EB}
\definecolor{preprinttitle}{HTML}{C81E2B}
\definecolor{preprintaccent}{HTML}{C81E2B}

\usepackage[
  colorlinks=true,
  linkcolor=linkblue,
  citecolor=linkblue,
  urlcolor=linkblue,
  pdftitle={Tacit: Learning to Learn from a Poor Gradient for Forward-Only Document Internalization},
  pdfauthor={Zhiyuan Gu, Xinxin Hu, Zehan Chen, Maofei Que, Weiyu Ning, Zicun Wang, Zherui Deng, Cen Luo, Yao Hu, Xiaolong Jiang, Pan Li},
  pdfsubject={Preprint},
  pdfkeywords={document internalization, test-time training, meta-learning, backpropagation-free learning, LoRA, language models}
]{hyperref}

\usepackage{amsmath}
\usepackage{amssymb}
\usepackage{mathtools}
\usepackage{amsthm}
\usepackage[capitalize,noabbrev]{cleveref}

\usepackage{algorithm}
\usepackage{algorithmic}
\usepackage{multirow}
\usepackage{multicol}
\usepackage{placeins}

\renewcommand{\headrulewidth}{0.4pt}
\renewcommand{\footrulewidth}{0.4pt}
\fancypagestyle{plain}{
  \fancyhf{}
  \fancyfoot[C]{\small\thepage}
  \renewcommand{\headrulewidth}{0pt}
  \renewcommand{\footrulewidth}{0.4pt}
}

\makeatletter
\renewcommand\section{\@startsection{section}{1}{\z@}%
  {-2.0ex \@plus -0.6ex \@minus -0.2ex}%
  {0.85ex \@plus 0.2ex}%
  {\normalfont\Large\sffamily\bfseries}}
\renewcommand\subsection{\@startsection{subsection}{2}{\z@}%
  {-1.6ex \@plus -0.5ex \@minus -0.2ex}%
  {0.60ex \@plus 0.15ex}%
  {\normalfont\large\sffamily\bfseries}}
\renewcommand\subsubsection{\@startsection{subsubsection}{3}{\z@}%
  {-1.3ex \@plus -0.4ex \@minus -0.15ex}%
  {0.45ex \@plus 0.15ex}%
  {\normalfont\normalsize\sffamily\bfseries}}
\makeatother

\theoremstyle{plain}
\newtheorem{theorem}{Theorem}[section]
\newtheorem{proposition}[theorem]{Proposition}

\theoremstyle{definition}

\theoremstyle{remark}

\DeclareRobustCommand{\method}{Tacit}
\DeclareRobustCommand{\methodbf}{\texorpdfstring{\textbf{Tacit}}{Tacit}}
\newcommand{\pg}{\hat G}

\newcommand{\KL}{\mathrm{KL}}
\newcommand{\N}{\mathrm{N}}

\newcommand{\preprintrepository}{\href{https://github.com/zhyGuGu/Tacit}{\textcolor{preprintaccent}{\texttt{https://github.com/zhyGuGu/Tacit}}}}
\newcommand{\preprintemphasis}[1]{\textcolor{preprintaccent}{\textbf{#1}}}

\newsavebox{\preprintsummarybox}
\newenvironment{preprintsummary}{%
  \par
  \begin{lrbox}{\preprintsummarybox}%
  \begin{minipage}{\dimexpr\linewidth-33pt\relax}%
}{%
  \end{minipage}%
  \end{lrbox}%
  \noindent
  \begin{tikzpicture}
    \node[fill=preprintfill,draw=preprintborder,line width=0.5pt,rounded corners=10pt,
      inner xsep=15pt,inner ysep=11pt,outer sep=0pt]
      {\usebox{\preprintsummarybox}};
  \end{tikzpicture}\par
}

\begin{document}

\thispagestyle{plain}
\begin{preprintsummary}
  {\raggedright
    {\sffamily\bfseries\color{preprinttitle}\fontsize{20.5}{24.0}\selectfont
      Tacit: Learning to Learn from a Poor Gradient \\
      for Forward-Only Document Internalization\par}
    \vspace{8pt}
    {\fontsize{10.0}{13.2}\selectfont\sffamily\bfseries
      \mbox{Zhiyuan Gu\textsuperscript{1,\dag}},
      \mbox{Xinxin Hu\textsuperscript{1,\dag}},
      \mbox{Zehan Chen\textsuperscript{1}},
      \mbox{Maofei Que\textsuperscript{1}},
      \mbox{Weiyu Ning\textsuperscript{1}},
      \mbox{Zicun Wang\textsuperscript{1}},
      \mbox{Zherui Deng\textsuperscript{1}},
      \mbox{Cen Luo\textsuperscript{1}},
      \mbox{Yao Hu\textsuperscript{1}},
      \mbox{Xiaolong Jiang\textsuperscript{1}},
      \mbox{Pan Li\textsuperscript{2}}\par}
    \vspace{4pt}
    {\fontsize{9.8}{12.5}\selectfont
      \textsuperscript{1}\,Xiaohongshu\quad
      \textsuperscript{2}\,Georgia Institute of Technology\quad
      \textsuperscript{\dag}\,Equal contribution\par}
  }
  \vspace{11pt}
  {\fontsize{9.8}{12.5}\selectfont\noindent
  Document internalization compiles a document into the weights of a language model, so that the model can answer later questions about the document without retaining the source text or its key--value cache. Existing approaches, however, face a trade-off between iterative feedback and deployment cost, since test-time backpropagation requires activation memory that grows with document length, while one-shot hypernetworks lack iterative error feedback, rely on very large training corpora, and often grow the adapter with document length. In light of recent progress in forward-only learning, we propose \preprintemphasis{\method{}}, a meta-trained compiler that streams documents of arbitrary length into a \textbf{fixed-rank adapter} over multiple forward passes. \method{} updates the adapter with a closed-form residual pseudo-gradient, which aligns poorly with the exact gradient in early layers, and we find that plugging this signal into an exact-gradient learner degrades accuracy, while meta-training under the same signal adapts the memory coordinates and step sizes and recovers most of the gap. On a 2B host model, \method{} stores a constant \textbf{15.3\,MB state} per document and keeps peak compilation memory at 7.8\,GiB up to 60K tokens, where standard backpropagation runs out of memory at 4K tokens, and it runs more than twice as fast as chunked checkpointed backpropagation while using less memory. Trained on a fraction of the corpora of prior hypernetworks, \method{} achieves higher document binding than these hypernetworks across in-domain, long-document, and cross-domain benchmarks, succeeds where a hypernetwork trained on the same data collapses, and transfers across model families to an 8B host, where it needs less than a third of the peak memory of a hypernetwork at 60K tokens.
  \par}
  \vspace{7pt}
  {\fontsize{9.6}{12.4}\selectfont
    \noindent{\sffamily\bfseries GitHub:}\enspace
    \preprintrepository\par
    \noindent{\sffamily\bfseries Correspondence:}\par
    \noindent\hspace*{0.75em}Xiaolong Jiang at \textcolor{preprintaccent}{\texttt{laige@xiaohongshu.com}}\par
    \noindent\hspace*{0.75em}Pan Li at \textcolor{preprintaccent}{\texttt{pan.li@scheller.gatech.edu}}\par}
\end{preprintsummary}

\section{Introduction}
\label{sec:intro}

\begin{figure}[t]
  \centering
  \includegraphics[width=0.90\textwidth]{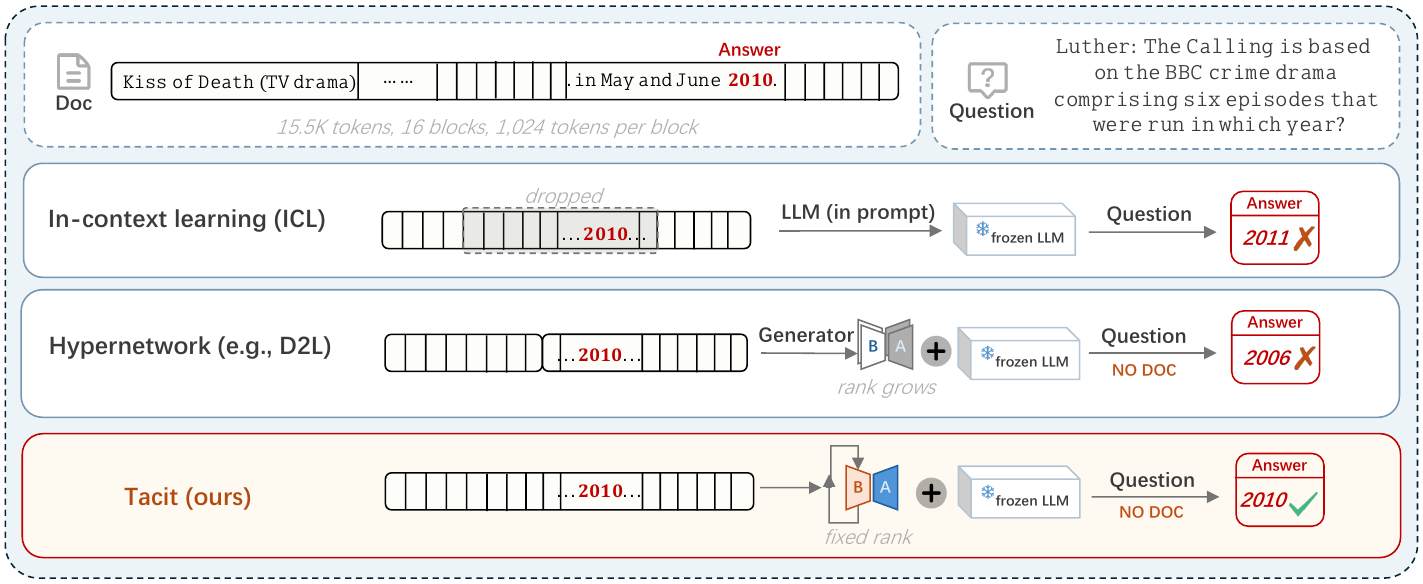}
  \caption{Answering a question about a 15.5K-token document after compilation, where the answer lies in block 10.}
  \label{fig:example}
\end{figure}

Question answering over a document with in-context learning (ICL) requires the document or its key--value cache at every query, and it loses the content beyond the context window (\cref{fig:example}). \emph{Document internalization} removes this requirement by compiling the document once into a compact set of weights, after which the text is discarded and later questions are answered from the weights alone.

To that end, a series of studies have compiled documents into adapters, including gradient-based test-time learners such as PERK \citep{chen2026perk} and one-shot hypernetworks such as Doc-to-LoRA (D2L) \citep{charakorn2026doc} and SHINE \citep{shine2026}. However, we have identified three key constraints among these prior solutions, which may hinder their deployment: (1) Test-time learners backpropagate through the frozen language model, which we refer to as the host model, for each document, so activation memory grows rapidly with document length and model size. For example, standard backpropagation through a 2B host model runs out of memory on an 80\,GB NVIDIA H800 GPU at 4K tokens. (2) One-shot hypernetworks depend on very large training corpora, and D2L, for example, is trained on about 3.2M contexts. (3) One-shot hypernetworks generate the adapter in one pass without iterative error feedback, and they can grow the adapter with the number of document chunks, so the rank of a D2L adapter reaches 72 on LongBench documents \citep{bai2024longbench}.

\begin{figure}[t]
  \centering
  \includegraphics[width=0.96\textwidth]{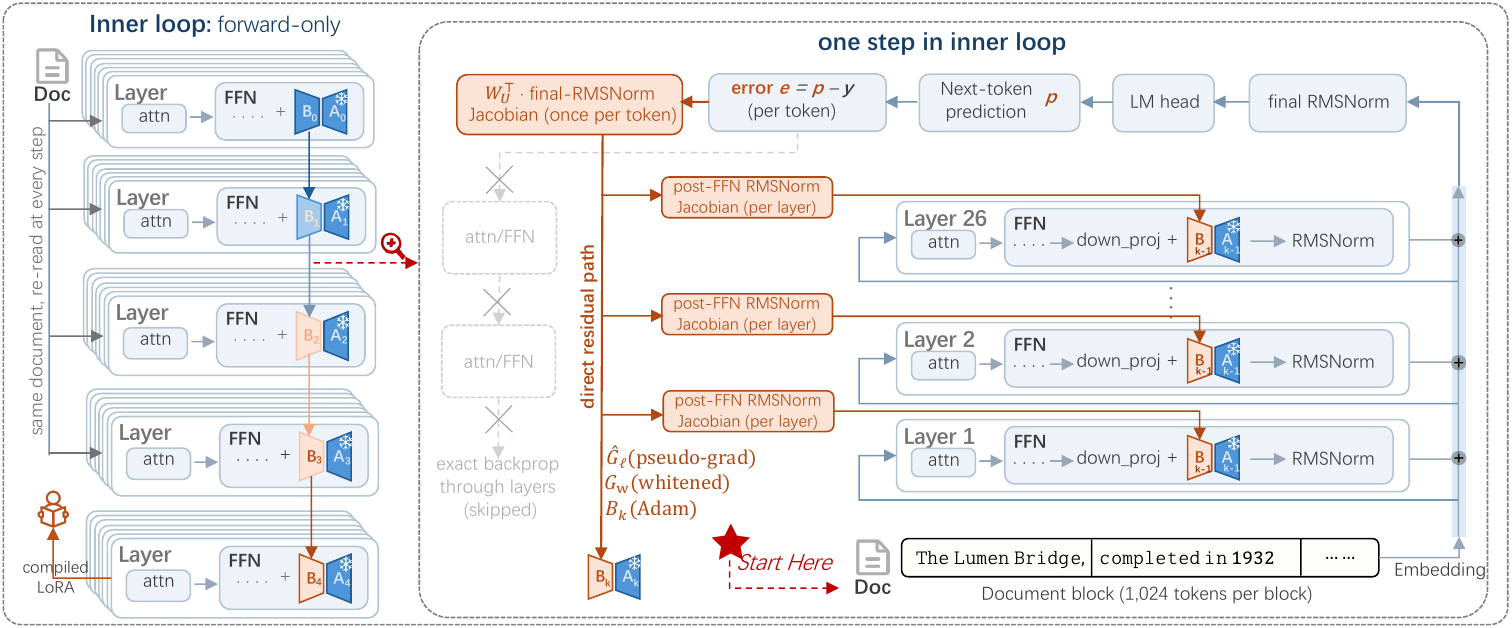}
  \caption{Compilation of a document into a LoRA adapter with forward passes only.}
  \label{fig:method}
\end{figure}

To tackle these challenges, we propose \methodbf{}, a meta-trained, forward-only compiler that combines iterative refinement of the memory with a constant per-document state (\cref{fig:method}). \method{} builds on the residual-stream pseudo-gradient of FPO \citep{patil2026forward}, which sends the next-token prediction error down the residual stream to every layer without backpropagation. We find that this signal cannot replace the exact gradient, since its cosine similarity with the exact gradient is close to zero in early layers, and substituting it into an exact-gradient meta-learner lowers accuracy sharply, while restricting the updates to the upper layers, where the cosine is high, lowers accuracy further. Therefore, we meta-train \method{} under the same forward-only signal that it uses at deployment, so that meta-training adapts the shared keys, whitening strengths, and signed step sizes to this signal.

Specifically, we view the low-rank adaptation (LoRA) \citep{hu2022lora} of each feed-forward down-projection as a key--value memory \citep{geva2021transformer}, where the keys are shared across documents and the values, which we call the content, are written for each document over $K{=}4$ passes. In each pass, \method{} streams the document block by block, accumulates the pseudo-gradient in a buffer of fixed size, whitens it in key space, and applies a closed-form Adam update, so peak memory depends only on the block size. With rank-128 adapters and the packing of several document blocks into one training sequence during a continuation phase, we meta-train \method{} from scratch with forward-only inner updates, so no exact-gradient pretraining is needed. Compared with exact-gradient learners, \method{} removes automatic differentiation from deployment, and compared with hypernetworks, it needs no external generator, stores a fixed 15.3\,MB matrix regardless of document length, and supports sequential writing of multiple documents into one adapter.

We evaluated \method{} on a frozen Gemma-2-2B host model across in-domain, long-document, and cross-domain question answering benchmarks, and on a frozen Qwen3-8B host model from a different model family. We measure how well an adapter binds to its document by the gain in F1 from the adapter of the correct document over the adapter of another document, which we call document binding. We find that \method{} achieves higher F1 and binding than D2L on all benchmarks while using 7.5\% of its training documents and preserving unrelated closed-book capabilities, and that it maintains strong document binding where a hypernetwork trained on the same data collapses. In addition, \method{} recovers over two thirds of the binding of 8K ICL on long documents, more than doubles the binding of non-iterative baselines when eight documents are written into one adapter, and holds peak memory at 7.8\,GiB up to 60K tokens while running faster than checkpointed backpropagation.

To summarize, we make the following contributions:
\begin{itemize}
  \item We propose \method{}, a meta-trained forward-only compiler that iteratively writes documents of arbitrary length, and several documents in sequence, into a fixed-rank key--value adapter (\cref{sec:method}).
  \item We analyze learning from a poor gradient and show why plugging the pseudo-gradient into an exact-gradient learner and selecting layers both fail, how whitening preconditions the key coordinates without aligning the gradient direction, and how meta-training adapts the step size of each layer (\cref{sec:mechanism}).
  \item We conduct experiments on in-domain, long-document, and cross-domain benchmarks, together with multi-document writing, deployment cost, and transfer to another model family, where we find that \method{} achieves higher document binding than prior hypernetworks with a constant per-document state (\cref{sec:results}).
\end{itemize}

\section{Related Work}
\label{sec:related}

\subsection{Document Internalization}
Context distillation and knowledge editing change what a model recalls \citep{askell2021general,snell2022learning,yang2025synthetic,meng2022locating,mitchell2022fast}, and recent methods train a compact representation of a long context, such as a trained key--value cache \citep{eyuboglu2026cartridges} or a knowledge module trained by deep context distillation \citep{caccia2025training}, or let the model generate its own training data for weight updates \citep{zweiger2025self}. These methods backpropagate through the host model for each new context. Hypernetworks avoid this cost by generating an adapter for a context in one forward pass \citep{chen2025generative,charakorn2025text,charakorn2026doc,shine2026,tack2024online,zhong2026clik}, while other methods keep a compressed form of the context or generate an adapter for each query \citep{mu2023learning,ge2024incontext,fang2026cache2lora}, and retrieval-augmented generation keeps the full text and retrieves passages at query time \citep{lewis2020retrieval}. In comparison to these methods, we compile each document without backpropagation into one fixed-rank state that does not depend on the query, and we refine this state iteratively.

\subsection{Test-Time Training and Meta-Learning}
Test-time training adapts the weights of a model to each input \citep{sun2020test,hardt2024test,sun2024learning,behrouz2024titans,feng2026inplace,tandon2025end}, and meta-learning trains the initialization, the step sizes, or the update rule of such adaptation \citep{finn2017model,li2017meta,andrychowicz2016learning,wu2018understanding}, including token weights for the online adaptation of language models \citep{hu2023meta}. PERK meta-learns a gradient-based document compiler \citep{chen2026perk}, yet it backpropagates through the host model for every compiled document. Building on these studies, we meta-learn the update rule of a compiler that uses only forward passes at deployment.

\subsection{Forward-Only Learning and Fast Weights}
FPO \citep{patil2026forward} applies residual pseudo-gradients to domain adaptation with hand-selected layers and without meta-learning, and related work trains networks with fixed random feedback, synthetic gradients, or gradient estimates from forward passes \citep{lillicrap2016random,nokland2016direct,jaderberg2017decoupled,baydin2022gradients,malladi2023fine,hinton2022forward}. Learned plasticity rules \citep{miconi2018differentiable,metz2019meta,lindsey2020learning} and fast weights updated by the delta rule \citep{geva2021transformer,schmidhuber1992learning,ba2016using,schlag2021linear,yang2024parallelizing} write information into weights with local updates. Building on these studies, we meta-learn a key--value memory and a step size for every layer, so that a poor forward-only signal becomes a useful update rule.

\section{Methodology}
\label{sec:method}

\subsection{Preliminaries}
\label{sec:setting}

We consider a frozen host model $f_W$ with weights $W$. A \emph{compiler} maps a document $x=(x_1,\dots,x_M)$ of $M$ tokens to an adapter $\Delta W(x)$, and a question $q$ about $x$ is subsequently answered by the adapted model $f_{W+\Delta W(x)}$ given $q$ alone. Compilation is forward-only, which means that it executes forward passes of $f_W$ and applies closed-form arithmetic to the resulting activations without automatic differentiation or computation graphs. The persistent storage for each document is constant in $M$, while offline meta-training of the compiler may use backpropagation.

\subsection{Overview of \method{}}

\begin{figure}[tbp]
  \centering
  \begin{minipage}[c]{0.44\textwidth}
    \centering
    \includegraphics[width=\linewidth]{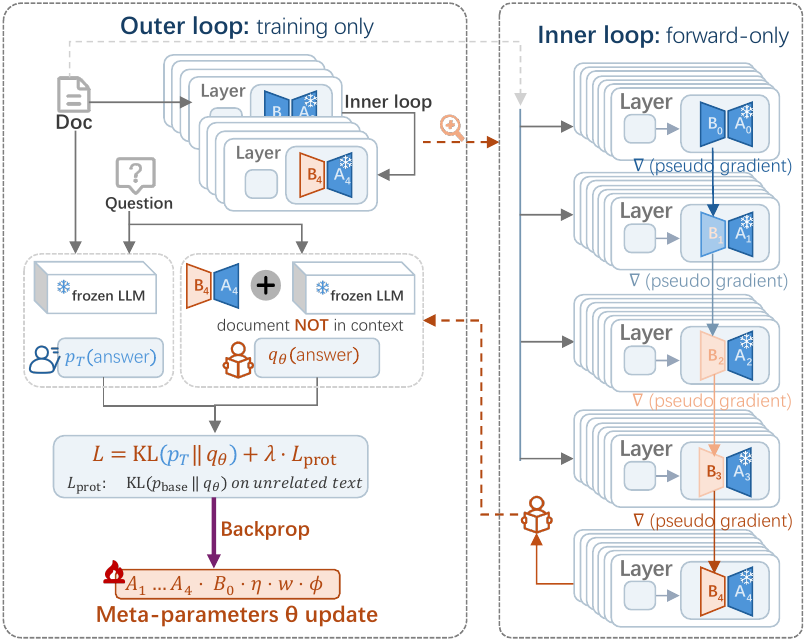}
    \caption{Offline meta-training of \method{}.}
    \label{fig:meta}
  \end{minipage}\hfill
  \begin{minipage}[c]{0.53\textwidth}
    \captionsetup{type=algorithm,position=top,skip=3pt}
    \hrule height 0.8pt \vspace{2pt}
    \caption{Forward-only compilation in \method{}.}
    \label{alg:compile}
    \vspace{2pt}\hrule height 0.4pt \vspace{4pt}
    {\footnotesize
    \begin{algorithmic}
      \STATE {\bfseries Input:} document $x_{1:M}$, host $f_W$, keys $A^{(0:K)}$, $B^{(0)}$, $\eta$, $\phi$, $w$
      \STATE $B\leftarrow B^{(0)}$;\; Adam moments $m,v\leftarrow 0$
      \FOR{$k=1$ {\bfseries to} $K$}
        \STATE $\pg_\ell, C_\ell\leftarrow 0$ for every layer $\ell$
        \FOR{each block $b$ of $x$}
          \STATE run $f_{W+BA^{(k-1)}}$ on $b$ and keep $y_{t,\ell}$ and $a_{t,\ell}{=}A_\ell^{(k-1)}z_{t,\ell}$
          \STATE compute $\epsilon_t$ by \cref{eq:top_error}
          \STATE $\pg_\ell\mathrel{+}=\frac{1}{N}\sum_{t\in b} w_t\hat g_{t,\ell}a_{t,\ell}^{\top}$;\; $C_\ell\mathrel{+}=\sum_{t\in b} w_t a_{t,\ell}a_{t,\ell}^{\top}$
        \ENDFOR
        \STATE whiten $\pg$ (\cref{eq:whiten}); update $m,v,B$ (\cref{eq:update})
      \ENDFOR
      \STATE {\bfseries Return:} $\Delta W_\ell=B_\ell A^{(K)}_\ell$ (store only $B$)
    \end{algorithmic}}
    \vspace{3pt}\hrule height 0.8pt
  \end{minipage}
\end{figure}

As illustrated in \cref{fig:method}, \method{} separates the parameters that are shared across documents from a compact memory that is written for each document. At deployment, \method{} compiles a document in $K{=}4$ passes, where each pass streams the document block by block with the current adapter, accumulates a forward-only pseudo-gradient (\cref{sec:pseudo}), whitens it in key space, and updates the content of the memory (\cref{sec:compile}). We summarize the procedure in \cref{alg:compile}. During offline meta-training, our compiler processes a document, discards the text, and is supervised by an open-book teacher that has the document in context (\cref{fig:meta}).

\subsection{The Adapter as a Key--Value Memory}

In layer $\ell$ of the host model, the feed-forward block computes gated activations $z_{t,\ell}\in\mathbb{R}^{d_{\mathrm{ff}}}$ at token position $t$, where $d_{\mathrm{ff}}$ is the feed-forward dimension, and projects them back to the residual stream of dimension $d$ with the down-projection $W_\ell\in\mathbb{R}^{d\times d_{\mathrm{ff}}}$. \method{} attaches a rank-$r$ adapter to this down-projection, so that the output of the block becomes
\begin{equation}
  y_{t,\ell}=\big(W_\ell+B_\ell A_\ell\big)\,z_{t,\ell},
  \;\; A_\ell\in\mathbb{R}^{r\times d_{\mathrm{ff}}},\; B_\ell\in\mathbb{R}^{d\times r}.
  \label{eq:adapter}
\end{equation}
Viewed as a key--value memory \citep{geva2021transformer}, the rows of $A_\ell$ are keys that map activations to $r$-dimensional addresses $a_{t,\ell}=A_\ell z_{t,\ell}$, and the columns of $B_\ell$ store the corresponding values. \method{} shares the keys across all documents and stores each document only in its content $B=\{B_\ell\}_{\ell=1}^{L}$, where $L$ is the number of layers. Across the $K$ inner steps, the keys follow a schedule $A^{(0)},A^{(1)},\dots,A^{(K)}$, where $A^{(0)}$ is a fixed random initialization and $A^{(1:K)}$ are meta-learned. Each document starts from a shared meta-learned initialization $B^{(0)}$ and is updated into $B^{(1)},\dots,B^{(K)}$. The answering adapter pairs the final content $B^{(K)}$ with the shared key $A^{(K)}$, so only $B^{(K)}$ is stored for each document \citep{zhu2024asymmetry,tian2024hydralora}.

\subsection{A Forward-Only Residual Pseudo-Gradient}
\label{sec:pseudo}

During compilation, the inner objective is the weighted next-token prediction loss over the $N$ prediction positions, $\mathcal{L}(x)=\frac{1}{N}\sum_t w_t\,\ell_t$, where $\ell_t=-\log p(x_{t+1}\mid x_{\le t})$ is the loss at position $t$ and $w_t$ is a token weight (\cref{sec:compile}). By \cref{eq:adapter}, the exact gradient with respect to $B_\ell$ is
\begin{equation}
  \nabla_{B_\ell}\mathcal{L}=\sum_t g_{t,\ell}\,a_{t,\ell}^{\top},
  \qquad g_{t,\ell}=\frac{\partial\mathcal{L}}{\partial y_{t,\ell}},
\end{equation}
where $g_{t,\ell}$ is the gradient of the loss with respect to the block output, and obtaining it requires backpropagation through every subsequent layer and attention position.

To remove backpropagation, we adopt the residual-stream approximation of FPO \citep{patil2026forward}. Let $e_t=\mathrm{softmax}(s_t)-\mathbf{1}_{x_{t+1}}$ denote the next-token prediction error, where $s_t$ are the logits and $\mathbf{1}_{x_{t+1}}$ is its one-hot target. For host models with logit soft-capping, such as Gemma-2 \citep{gemmateam2024gemma2}, the logits are $s_t=c\tanh(u_t/c)$ with cap $c$ and $u_t=W_U\N_{\mathrm{fin}}(h_t)$, where $h_t$ is the final hidden state, $\N_{\mathrm{fin}}$ is the final RMSNorm, and $W_U$ is the unembedding matrix. The resulting top error is
\begin{equation}
  \epsilon_t=J_{\mathrm{fin}}(h_t)^{\top}W_U^{\top}
  \big[\big(1-\tanh^2(u_t/c)\big)\odot e_t\big],
  \label{eq:top_error}
\end{equation}
where $J_{\mathrm{fin}}$ is the closed-form Jacobian of the final RMSNorm \citep{zhang2019root} and $\odot$ denotes the elementwise product. For models without logit soft-capping, such as Qwen3, the factor $1-\tanh^2(u_t/c)$ is omitted (\cref{app:derivation}). The pseudo-gradient sends $\epsilon_t$ down the residual stream to layer $\ell$, ignores the intermediate attention and feed-forward Jacobians, and applies the Jacobian $J_\ell$ of the normalization that follows the feed-forward block of layer $\ell$, or the identity if there is none, which gives
\begin{equation}
  \hat g_{t,\ell}=J_\ell(y_{t,\ell})^{\top}\epsilon_t,
  \qquad
  \pg_\ell=\frac{1}{N}\sum_t w_t\,\hat g_{t,\ell}\,a_{t,\ell}^{\top},
  \label{eq:pseudo}
\end{equation}
where $\pg_\ell$ is the pseudo-gradient of layer $\ell$. The top error $\epsilon_t$ is computed once per token and reused in all layers, so the update is a delta-rule outer-product write \citep{widrow1960adaptive,schmidhuber1992learning,schlag2021linear}.

\paragraph{Streaming Accumulation over Arbitrary Length.}
At inner step $k$, we split the document into blocks, where the blocks have disjoint sets of prediction positions $T_b$ and $N=\sum_b |T_b|$. Each block is processed with the current adapter $B^{(k-1)}A^{(k-1)}$ and accumulated in the same coordinates:
\begin{equation}
  \pg_\ell^{(k)}
  =\frac{1}{N}\sum_b\sum_{t\in T_b}
    w_t\,\hat g_{t,\ell}^{(k)}\big(A_\ell^{(k-1)}z_{t,\ell}^{(k)}\big)^\top.
  \label{eq:document_sum}
\end{equation}
Once the outer products of a block enter the $d\times r$ buffer, its activations are freed, so peak memory depends only on block size and the state has a fixed rank (\cref{app:blocks}).

\subsection{Whitened Iterative Compilation}
\label{sec:compile}

Compilation runs $K{=}4$ passes over the document (\cref{alg:compile}). After all blocks are processed at step $k$, we compute the token-weighted Gram matrix $C_\ell^{(k)}$ of the collected addresses in key space. With the layer and step indices suppressed, our Gemma-2 implementation normalizes this matrix by its trace and applies a damped solve on the right side,
\begin{align}
  \widetilde C &= \frac{r(C+C^\top)}{2(\operatorname{tr}(C)+10^{-6})},
  & \gamma &= 6\,\sigma(\phi), \\
  G_{\mathrm w} &= (1+\gamma)\,\pg\,(I+\gamma\widetilde C)^{-1},
  \label{eq:whiten}
\end{align}
where $\sigma$ is the logistic function, $\gamma$ is the whitening strength, and $\phi$ is meta-learned for each layer and inner step. We use $G_{\mathrm w}$ in a closed-form, bias-corrected Adam update \citep{kingma2015adam,loshchilov2019decoupled}:
\begin{equation}
  B^{(k)}_\ell=B^{(k-1)}_\ell-\eta_{\ell,k}\Big(
  \frac{\hat m^{(k)}_\ell}{\sqrt{\hat v^{(k)}_\ell}+\varepsilon_{\ell,k}}
  +\lambda B^{(k-1)}_\ell\Big),
  \label{eq:update}
\end{equation}
where $\hat m_\ell^{(k)}$ and $\hat v_\ell^{(k)}$ are the bias-corrected Adam moments of $G_{\mathrm w,\ell}$, which are reset before each document (\cref{app:adam}), $\varepsilon_{\ell,k}$ is a relative stability constant, $\lambda$ is the decoupled weight decay, and $\eta_{\ell,k}$ is a meta-learned signed step size for each layer and inner step. After each update, the active key switches to $A^{(k)}$, so the next pass accesses the updated memory through new coordinates. Following PERK \citep{chen2026perk} and CaMeLS \citep{hu2023meta}, a two-layer multilayer perceptron (MLP) predicts the token weights $w_t$ from the final normalized hidden state. We update $B$ once after every full pass, so that the facts in one block shape the errors in all other blocks on the next pass.

\subsection{Meta-Training Objective and Curriculum}
\label{sec:meta}

We train the shared parameters $\theta=\{A^{(1:K)},B^{(0)},\eta,w,\phi\}$ offline, where $w$ denotes the parameters of the token-weight MLP, so that the compiled model $p_\theta$ answers questions without $x$ like an open-book teacher $p_T$ with $x$ in context. The outer objective combines distillation on question--answer pairs $(q,a)$ with a protection penalty on unrelated text $u$:
\begin{align}
  \mathcal{J}(\theta)&=\mathbb{E}_x\big[\mathcal{J}_{\mathrm{QA}}+\lambda_{\mathrm{p}}\mathcal{J}_{\mathrm{prot}}\big], \label{eq:outer}\\
  \mathcal{J}_{\mathrm{QA}}&=\sum_{(q,a)}\sum_j
    \KL\big(p_T(\cdot\mid x,q,a_{<j})\,\big\|\,p_\theta(\cdot\mid q,a_{<j})\big),
    \nonumber\\
  \mathcal{J}_{\mathrm{prot}}&=\mathbb{E}_u\,
    \KL\big(p_W(\cdot\mid u)\,\big\|\,p_\theta(\cdot\mid u)\big),
    \nonumber
\end{align}
where $p_W$ is the host model without an adapter, $a_{<j}$ denotes the first $j-1$ answer tokens, $\KL$ is the Kullback--Leibler divergence, and $\lambda_{\mathrm p}$ is the protection weight. We supervise only the final memory $B^{(K)}A^{(K)}$ and truncate the derivatives through the inner loop (\cref{app:weight_gradient}).

\paragraph{Curriculum and Training from Scratch.}
Meta-training uses forward-only inner updates from initialization to completion, so no exact-gradient pretraining is needed, and we find that starting from an exact-gradient checkpoint performs worse than training from scratch on every benchmark once whitening and rank-128 adapters are used (\cref{sec:ablations}). The first phase trains on unpacked passages, which contain one document each. The continuation phase mixes unpacked passages with packed sequences of four to eight target and distractor blocks and supervises only the questions about the target blocks, which teaches the fixed-rank memory to suppress interference across blocks.

\subsection{The Novelty of \method{}}
\label{sec:novelty}

\method{} differs from prior document compilers in four components: (1) \emph{forward-only iterative compilation}, which refines the memory over multiple passes and accumulates each block into a fixed-size buffer, so it keeps iterative error feedback at constant memory for any document length; (2) \emph{an update rule meta-learned under the forward-only signal}, which keeps all layers active and trains a signed step size for each layer and inner step under the pseudo-gradient that it uses at deployment (\cref{sec:mechanism}); (3) \emph{damped key-space whitening} with a meta-learned strength, which preconditions the addresses before each update; and (4) \emph{a shared key schedule with per-document content}, which stores only $B$ for each document, so several documents can be written sequentially into one fixed-rank matrix (\cref{sec:multidoc}). To our knowledge, \method{} is the first document compiler that meta-learns its update rule under a forward-only signal.

\section{Experiment Settings}
\label{sec:experiments}

We conduct experiments to address the following four research questions. \textbf{RQ1}: Does \method{} outperform one-shot hypernetworks on in-domain, long-document, and cross-domain benchmarks, including when both are trained on the same data? \textbf{RQ2}: How does meta-training make the poor pseudo-gradient usable? \textbf{RQ3}: How do the components of \method{} contribute to its performance? \textbf{RQ4}: How efficient is \method{} at deployment and in meta-training?

\subsection{Benchmarks}
\label{sec:setup}

We evaluate on four panels (\cref{app:eval}), including \emph{In-Domain Val} and \emph{In-Domain Test}, which cover Natural Questions (NQ), TriviaQA RC, and Quoref \citep{kwiatkowski2019natural,joshi2017triviaqa,dasigi2019quoref}, with the test split evaluated only once; four zero-shot long-document tasks from \emph{LongBench} \citep{bai2024longbench}; and three zero-shot \emph{Cross-Domain} benchmarks for biomedical, narrative, and legal question answering \citep{moller2020covidqa,xu2022fairytaleqa,hendrycks2021cuad}. Within each panel, we macro-average the scores across sources.

\subsection{Evaluation Metrics}
\label{sec:metrics}

Attaching an adapter can change the output format or the closed-book recall of the model even when the adapter carries no information about the document. To separate these effects from the use of the document, we report four metrics (\cref{app:eval}): (1) \emph{correct F1}, the F1 of answers under the adapter of the document itself; (2) \emph{mismatched F1}, the F1 of answers under the adapter of a fixed donor document from the same source; (3) \emph{binding}, the difference between correct F1 and mismatched F1; and (4) \emph{protection}, the F1 on unrelated closed-book questions with the adapter attached, where a higher value indicates less harm to the host model. A model that relies on the compiled document is expected to answer from the donor document when given the wrong adapter, so mismatched F1 typically falls below the closed-book F1 of the base model, as it also does for ICL and for exact-gradient compilation. Therefore, we report binding together with protection and with the gain in correct F1 over the base model, which ensures that a method cannot raise its binding by eroding closed-book recall.

\subsection{Baselines}

We compare \method{} with four categories of baselines (\cref{app:baselines}): (1) the closed-book host model (\emph{Base}) and ICL truncated to an 8K-token window (\emph{8K ICL}); (2) the released one-shot hypernetworks, including the Gemma-2-2B checkpoint of \emph{D2L} \citep{charakorn2026doc} and the Qwen3-8B checkpoints \emph{SHINE-1QA} and \emph{SHINE-MQA} \citep{shine2026}; (3) \emph{D2L-Matched}, which we trained on the same document pool and in the same question order as \emph{\method{}-Matched}, our model after the first training phase, to control for the training corpus; and (4) exact-gradient learners with the same host model and rank, including \emph{Exact-Grad}, a PERK-style compiler meta-trained with exact gradients, its chunked and checkpointed variant, and test-time training without meta-learning. To ensure a fair comparison, all adapter methods use identical prompts and greedy decoding and receive the full document as input. We report hyperparameters, data, and compute in \cref{app:training}.

\begin{table}[t]
  \caption{Main results on in-domain, long-document, and cross-domain question answering.}
  \label{tab:main}
  \centering
  \footnotesize
  \renewcommand{\arraystretch}{1.05}
  \setlength{\tabcolsep}{2.4pt}
  \begin{tabularx}{0.94\textwidth}{l c ccc *{10}{Y}}
    \toprule
    & & & & & \multicolumn{2}{c}{\textbf{In-Dom.\ Val}}
    & \multicolumn{2}{c}{\textbf{In-Dom.\ Test}}
    & \multicolumn{2}{c}{\textbf{LongBench}}
    & \multicolumn{2}{c}{\textbf{Cross-Dom.}}
    & \multicolumn{2}{c}{\textbf{Average}} \\
    \cmidrule(lr){6-7} \cmidrule(lr){8-9} \cmidrule(lr){10-11} \cmidrule(lr){12-13} \cmidrule(lr){14-15}
    Method & Host & No text & Fixed & Iter. & F1 & Bind & F1 & Bind & F1 & Bind & F1 & Bind & F1 & Bind \\
    \midrule
    Base & 2B & -- & -- & -- & 28.41 & 0.00 & 25.73 & 0.00 & 14.43 & 0.00 & 6.82 & 0.00 & 18.85 & 0.00 \\
    8K ICL & 2B & $\times$ & $\times$ & -- & 78.53 & 55.70 & 76.24 & 55.34 & 34.97 & 20.33 & 67.17 & 57.96 & 64.23 & 47.33 \\
    \midrule
    D2L & 2B & \checkmark & $\times$ & $\times$ & 54.24 & 41.61 & 48.10 & 37.45 & 17.30 & 6.09 & 41.93 & 32.78 & 40.39 & 29.48 \\
    SHINE-1QA & 8B & \checkmark & \checkmark & $\times$ & 58.89 & 36.74 & \textbf{56.34} & 38.57 & 23.80 & 11.44 & 38.45 & 28.80 & 44.37 & 28.89 \\
    SHINE-MQA & 8B & \checkmark & \checkmark & $\times$ & 56.28 & 39.73 & 51.43 & 37.92 & 19.94 & 7.75 & 35.91 & 27.84 & 40.89 & 28.31 \\
    \midrule
    D2L-Matched & 2B & \checkmark & $\times$ & $\times$ & 31.22 & 4.02 & 25.85 & 2.56 & 13.67 & 0.59 & 11.05 & 0.28 & 20.45 & 1.86 \\
    \methodbf{}-Matched & 2B & \checkmark & \checkmark & \checkmark & 58.24 & 41.35 & 55.49 & \textbf{42.52} & \textbf{27.01} & 13.86 & 41.32 & 31.82 & 45.51 & 32.39 \\
    \rowcolor{oursrow}
    \methodbf{} & 2B & \checkmark & \checkmark & \checkmark & \textbf{58.97} & \textbf{42.71} & 55.66 & 42.50 & 26.39 & \textbf{13.96} & \textbf{43.37} & \textbf{34.14} & \textbf{46.10} & \textbf{33.33} \\
    \bottomrule
  \end{tabularx}\par\vspace{4pt}
  \begin{minipage}{0.94\textwidth}
    \footnotesize Note: 2B and 8B denote Gemma-2-2B-it and Qwen3-8B. No text, Fixed, and Iter.\ mark discarded text, constant state, and iterative feedback; bold marks the best adapter. Host-matched 8B in \cref{tab:qwen8b}.
  \end{minipage}
\end{table}

\section{Results}
\label{sec:results}

\subsection{Main Experimental Results (RQ1)}
\label{sec:main}

\Cref{tab:main} reports the main experimental results on the four panels together with the deployment properties of each method, and we make the following observations from the results.

First, on both in-domain splits, \method{} achieves higher F1 and binding than D2L and SHINE-MQA, and it preserves the closed-book capability of the host model on unrelated questions, while D2L reduces it (\cref{tab:protection}). Compared with SHINE-1QA, \method{} achieves higher binding on every split with a $5.7\times$ smaller per-document state, while SHINE-1QA obtains a similar or higher F1 largely from closed-book recall, as its mismatched F1 is higher.

Second, when the two models are trained on the same 181K-document pool, D2L-Matched trains smoothly, yet its adapters collapse toward one adapter and its binding stays low on every panel (\cref{app:baselines}), which is consistent with reports that one-shot hypernetworks rely on corpora with millions of contexts \citep{charakorn2026doc,zhong2026clik}. On the same data, \method{}-Matched achieves nearly 40 points more binding than D2L-Matched on the test split, outperforms the released D2L on the test split and on long documents, and nearly matches the full \method{}.

\vspace{4pt}
\noindent\begin{minipage}[c]{0.47\textwidth}
  \setlength{\parindent}{1em}%
  \indent Third, on LongBench, \method{} streams up to 59 blocks into one 15.3\,MB adapter, while D2L concatenates chunk adapters and 8K ICL drops the middle of the document. \method{} achieves higher F1 and binding than every external adapter on average and recovers over two thirds of the binding of 8K ICL, compared with 30\% for D2L and 56\% for SHINE-1QA. \method{} also achieves the highest binding among the external adapters on every long-document task (\cref{fig:long}), and it outperforms 8K ICL on HotpotQA (\cref{tab:per_source_lb}).

  Fourth, on biomedical, narrative, and legal question answering (\cref{tab:per_source_ood}), \method{} achieves the highest macro F1 and binding among all adapter methods with 7.5\% of the training documents of D2L, while preserving protection (\cref{tab:protection}). In paired bootstrap tests clustered by document, the gains of \method{} remain significant after Holm correction over D2L in In-Domain Val F1 and on LongBench, and over SHINE-1QA in In-Domain Val binding and on Cross-Domain.
\end{minipage}\hfill
\begin{minipage}[c]{0.49\textwidth}
  \centering
  \includegraphics[width=\linewidth]{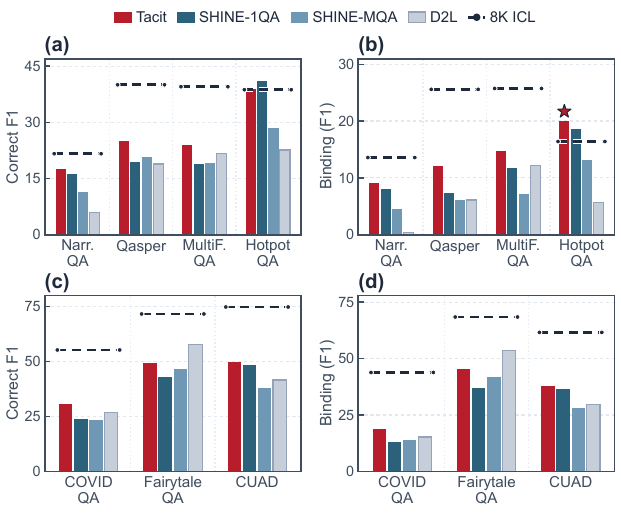}
  \captionof{figure}{Zero-shot F1 (a, c) and binding (b, d) on LongBench and Cross-Domain tasks.}
  \label{fig:long}
\end{minipage}
\vspace{4pt}

\subsection{Learning from a Poor Gradient (RQ2)}
\label{sec:mechanism}

We ran the rule-crossing, layer-selection, and step-size analyses on Gemma-2-2B In-Domain Val, with every learner meta-trained for 2K steps at $r{=}128$.

\begin{figure}[htbp]
  \centering
  \begin{minipage}[c]{0.45\textwidth}
    \captionsetup{type=table,position=top,skip=4pt}
    \caption{In-Domain Val F1 and binding (in parentheses) by meta-training and deployment rule at 2K steps.}
    \label{tab:cross}
    \centering
    \footnotesize
    \renewcommand{\arraystretch}{1.06}
    \setlength{\tabcolsep}{3.5pt}
    \begin{tabularx}{\linewidth}{l Y Y}
      \toprule
      & \multicolumn{2}{c}{Deployed with} \\
      \cmidrule(lr){2-3}
      Meta-trained with & Exact grad. & Pseudo-grad. \\
      \midrule
      Exact gradient & 60.04 (44.00) & 45.75 (35.17) \\
      \rowcolor{oursrow}
      \methodbf{}, pseudo-grad. & 40.91 (27.23) & \textbf{55.13} (\textbf{37.79}) \\
      \midrule
      Base model, no doc. & \multicolumn{2}{c}{28.41 (0.00)} \\
      \bottomrule
    \end{tabularx}
  \end{minipage}\hfill
  \begin{minipage}[c]{0.52\textwidth}
    \centering
    \includegraphics[width=\linewidth]{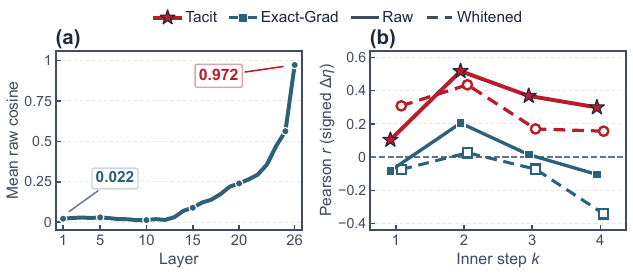}
    \caption{Gradient fidelity and learned step sizes on 64 documents.}
    \label{fig:fidelity}
  \end{minipage}
\end{figure}

\paragraph{Crossing the Training and Deployment Rules.}
To see whether the pseudo-gradient can replace the exact gradient, we crossed the update rules of meta-training and deployment. \Cref{tab:cross} reports the results, where we observe that each learner performs well only under its own training rule. At the first inner step, the cosine between the raw pseudo-gradient and the exact gradient falls from 0.972 in the final layer to 0.022 in the first. Plugging this signal into the exact-gradient meta-learner lowers F1 by 14.3 points and keeps only about half of its gain over the base model, while test-time training without meta-learning reaches only 40.4 F1 with exact and 33.4 F1 with pseudo-gradients. Meta-training under the pseudo-gradient recovers 9.4 points and 84.5\% of the exact-gradient gain over the base model, yet its accuracy drops sharply with exact gradients. At 2K steps, \method{} already outperforms Exact-Grad on LongBench in F1 and binding (\cref{app:baselines}).

\paragraph{Restricting Updates to Upper Layers.}
Since the cosine similarity rises with depth, restricting the updates to the upper layers would remove the least accurate signals. We find, however, that updating only the final 4, 8, or 13 layers lowers F1 to 37.7, 43.6, and 45.0, respectively, all below the 45.75 F1 of updating all 26 layers, which suggests that early layers still carry a useful signal even though their pseudo-gradients are nearly orthogonal to the exact gradient.

\paragraph{Learned Step Sizes across Layers.}
Meta-training keeps all layers active and learns a continuous step size for each layer and inner step. \Cref{fig:fidelity} reports the correlation between these step sizes and the gradient fidelity of each layer, where we observe that, across all four inner steps, the signed step-size changes of \method{} correlate positively with the cosine of each layer for both raw and whitened gradients, while the correlations of the exact-gradient learner weaken and become negative at steps 1, 3, and 4 after whitening.

\paragraph{Role of Coordinate Whitening.}
To understand how whitening stabilizes compilation, we measured the geometry of the key space on 64 public documents (\cref{app:geometry}). We find that damped whitening reduces the median condition number of the Gram matrix by $38.3\times$ and raises its effective rank from 3.1 to 88.4, while it lowers the mean cosine with the exact gradient from 0.097 to 0.034. Whitening, therefore, preconditions the key coordinates without aligning the update with the exact gradient (\cref{app:whitening_theory}). In addition, setting the 18 negative step sizes that meta-training learns to zero lowers the LongBench binding by 2.45, which suggests that meta-training turns the poor gradient approximation into a different update rule adapted to the key-space geometry.

\subsection{Ablation Studies (RQ3)}
\label{sec:ablations}

To assess each component, we compared deployment variants with fixed weights, variants retrained for 2K steps, and variants of full training. \Cref{tab:ablation} in \cref{app:eval} reports the results, from which we make the following observations. First, in panel~(a), disabling whitening collapses accuracy, keeping the memory at $B^{(0)}$ yields zero binding, and breaking the closed-loop feedback lowers accuracy sharply. Restricting compilation to the first block hurts mainly long documents, and fewer passes lower binding, likely because meta-training supervises only the final step. Second, in panel~(b), removing whitening, breaking the closed-loop feedback, halving the rank to 64, or using fewer passes each lowers accuracy everywhere, and halving the rank hurts long-document binding most. Third, in panel~(c), a second seed of the full model reaches similar in-domain scores. Longer training on unpacked passages lowers long-document binding, while packing avoids this loss and yields the highest cross-domain F1. Training from scratch outperforms the exact-gradient warm start on every metric, while six inner steps lower accuracy everywhere, likely because of longer truncation \citep{wu2018understanding}.

\subsection{Deployment and Training Efficiency (RQ4)}
\label{sec:cost}

\begin{table}[htbp]
  \caption{Deployment cost on one H800 GPU in median latency (ms) / peak memory (GiB).}
  \label{tab:cost}
  \centering
  \footnotesize
  \renewcommand{\arraystretch}{1.05}
  \setlength{\tabcolsep}{7pt}
  \begin{tabularx}{0.94\textwidth}{L c Y Y Y}
    \toprule
    Method & MB & 4K tok & 8K tok & 60K tok \\
    \midrule
    \multicolumn{5}{l}{\emph{A. Gemma-2-2B deployment}} \\
    \cmidrule(lr){1-5}
    D2L & 4.8--38.3 & 233 / 18.3 & 406 / 18.3 & 4{,}624 / 39.1 \\
    Exact-Grad, $K{=}4$ & 15.3 & OOM & OOM & OOM \\
    Exact (chunk+ckpt) & 15.3 & 3{,}320 / 10.0 & 5{,}848 / 10.0 & 39{,}881 / 10.5 \\
    \rowcolor{oursrow}
    \methodbf{}, $K{=}4$ & 15.3 & 1{,}313 / \textbf{7.8} & 2{,}458 / \textbf{7.8} & 17{,}411 / \textbf{7.8} \\
    \midrule
    \multicolumn{5}{l}{\emph{B. Qwen3-8B deployment}} \\
    \cmidrule(lr){1-5}
    SHINE-1QA & 87.3 & 309 / 39.5 & 520 / 42.6 & 6{,}359 / 75.5 \\
    \methodbf{}, $r{=}128$ & 37.8 & 1{,}895 / \textbf{19.7} & 3{,}330 / \textbf{19.7} & 22{,}991 / \textbf{19.7} \\
    \rowcolor{oursrow}
    \methodbf{}, $r{=}256$ & 75.5 & 1{,}769 / 21.7 & 3{,}400 / 21.8 & 23{,}752 / 21.8 \\
    \bottomrule
  \end{tabularx}\par\vspace{4pt}
  \begin{minipage}{0.94\textwidth}
    \footnotesize Note: MB is the per-document state in bfloat16, reaching 8 chunks and rank 72 for D2L at 60K, and OOM means out of memory. Exact (chunk+ckpt) computes the same gradients as Exact-Grad.
  \end{minipage}
\end{table}

\Cref{tab:cost} reports the compilation cost on one H800 GPU under BF16 precision (\cref{app:cost}), where we observe that standard backpropagation runs out of memory at 4K tokens. Chunked checkpointing keeps the exact gradients and the accuracy in \cref{tab:cross}, yet it still requires automatic differentiation at test time, uses 2.7\,GiB more memory, and runs $2.3\times$ slower than \method{} at 60K tokens. Since \method{} releases the activations of each block immediately, computes the vocabulary projection in windows of 256 tokens, and reuses the native BF16 output head, it holds peak memory at 7.8\,GiB up to 60K tokens on Gemma-2-2B and at most 21.8\,GiB on Qwen3-8B, compared with 39.1\,GiB for D2L and 75.5\,GiB for SHINE-1QA (\cref{tab:cost_ext}). The difference becomes larger in offline meta-training, since forward-only inner updates on Qwen3-8B across 16 GPUs reduce peak memory from 70.5 to 49.5\,GiB per GPU and run $1.8\times$ faster per step.

\subsection{Sequential Multi-Document Writing}
\label{sec:multidoc}

\begin{table}[tbp]
  \caption{Correct F1 and binding after writing $N$ documents into one adapter.}
  \label{tab:multidoc}
  \centering
  \footnotesize
  \renewcommand{\arraystretch}{1.05}
  \setlength{\tabcolsep}{4pt}
  \begin{tabularx}{0.94\textwidth}{l *{8}{Y}}
    \toprule
    & \multicolumn{2}{c}{$N{=}1$}
    & \multicolumn{2}{c}{$N{=}2$}
    & \multicolumn{2}{c}{$N{=}4$}
    & \multicolumn{2}{c}{$N{=}8$} \\
    \cmidrule(lr){2-3} \cmidrule(lr){4-5} \cmidrule(lr){6-7} \cmidrule(lr){8-9}
    Method & F1 & Bind & F1 & Bind & F1 & Bind & F1 & Bind \\
    \midrule
    D2L sum$^{\dagger}$ & 56.1 & \textbf{42.2} & 31.0 & 22.4 & 6.6 & 4.1 & 0.5 & 0.2 \\
    D2L concat$^{\ddagger}$ & 56.1 & \textbf{42.2} & 39.5 & 26.2 & 26.6 & 15.3 & 14.6 & 7.9 \\
    \methodbf{} avg.$^{\dagger}$ & \textbf{57.8} & 41.5 & 49.3 & 29.2 & 37.9 & 16.1 & 30.3 & 7.8 \\
    \methodbf{} seq. & \textbf{57.8} & 41.5 & 43.6 & 29.2 & 35.2 & \textbf{23.4} & 23.9 & \textbf{16.2} \\
    \rowcolor{oursrow}
    \methodbf{} damped & \textbf{57.8} & 41.5 & \textbf{50.5} & \textbf{31.9} & \textbf{40.7} & 20.8 & \textbf{32.6} & 13.0 \\
    \midrule
    Exact-Grad seq.$^{\mathsection}$ & 60.2 & 44.1 & 52.1 & 34.7 & 45.7 & 27.7 & 38.5 & 21.8 \\
    \bottomrule
  \end{tabularx}\par\vspace{4pt}
  \begin{minipage}{0.94\textwidth}
    \footnotesize Note: $^{\dagger}$Independent adapters merged. $^{\ddagger}$Raw texts concatenated, with growing rank. $^{\mathsection}$Exact-gradient upper bound after 2K steps. RMS damping ($\Delta_1{=}\delta_1$; $\Delta_j{=}0.80\Delta_{j-1}{+}0.60\delta_j$ for $j{\ge}2$, zero retraining) keeps protection at 12.3--12.4 for $N{\in}\{2,4,8,16\}$ and 11.15 at $N{=}1$ (\cref{tab:multidoc_full}).
  \end{minipage}
\end{table}

Since compilation is iterative, \method{} can also write several documents sequentially into one fixed-rank memory, where each document is processed with the prior memory attached (\cref{app:multidoc}). \Cref{tab:multidoc} reports the results, where we observe that the sequential variants of \method{} achieve the highest binding among the forward-only methods from $N{=}2$ to $N{=}8$, while the summed D2L adapters collapse by $N{=}4$. Damped merging, which needs no retraining, achieves the highest forward-only F1 and keeps protection above 12.2.

\subsection{Transfer to Qwen3-8B}
\label{sec:scaling8b}

\begin{table}[tbp]
  \caption{Host-matched results on Qwen3-8B across all four benchmarks.}
  \label{tab:qwen8b}
  \centering
  \footnotesize
  \renewcommand{\arraystretch}{1.05}
  \setlength{\tabcolsep}{2.6pt}
  \begin{tabularx}{0.94\textwidth}{l c *{10}{Y}}
    \toprule
    & & \multicolumn{2}{c}{\textbf{In-Dom.\ Val}}
    & \multicolumn{2}{c}{\textbf{In-Dom.\ Test}}
    & \multicolumn{2}{c}{\textbf{LongBench}}
    & \multicolumn{2}{c}{\textbf{Cross-Dom.}}
    & \multicolumn{2}{c}{\textbf{Average}} \\
    \cmidrule(lr){3-4} \cmidrule(lr){5-6} \cmidrule(lr){7-8} \cmidrule(lr){9-10} \cmidrule(lr){11-12}
    Method (Qwen3-8B) & MB & F1 & Bind & F1 & Bind & F1 & Bind & F1 & Bind & F1 & Bind \\
    \midrule
    Base & -- & 30.50 & 0.00 & 27.03 & 0.00 & 16.86 & 0.00 & 9.61 & 0.00 & 21.00 & 0.00 \\
    8K ICL & -- & 78.76 & 58.44 & 79.41 & 61.43 & 43.72 & 33.84 & 69.18 & 60.78 & 67.77 & 53.62 \\
    \midrule
    SHINE-1QA & 87.3 & \textbf{58.89} & 36.74 & \textbf{56.34} & 38.57 & 23.80 & \textbf{11.44} & 38.45 & 28.80 & 44.37 & 28.89 \\
    SHINE-MQA & 87.3 & 56.28 & \textbf{39.73} & 51.43 & 37.92 & 19.94 & 7.75 & 35.91 & 27.84 & 40.89 & 28.31 \\
    \midrule
    \methodbf{}, $r{=}128$, 6K & 37.8 & 53.60 & 35.15 & 51.01 & 35.44 & 24.31 & 8.93 & 40.82 & 31.61 & 42.43 & 27.78 \\
    \rowcolor{oursrow}
    \methodbf{}, $r{=}256$, 6K & 75.5 & 56.15 & 37.92 & 53.83 & \textbf{40.51} & \textbf{24.45} & 9.72 & \textbf{45.07} & \textbf{36.17} & \textbf{44.87} & \textbf{31.08} \\
    \bottomrule
  \end{tabularx}\par\vspace{4pt}
  \begin{minipage}{0.94\textwidth}
    \footnotesize Note: MB is BF16 state; bold marks the best adapter. Full per-source results appear in \cref{tab:per_source_8b}.
  \end{minipage}
\end{table}

To evaluate transfer to another model family, we applied the same procedure to the frozen Qwen3-8B at ranks 128 and 256. \Cref{tab:qwen8b} reports the results, where we observe that rank 256 improves every panel over rank 128 and achieves higher average F1 and binding than both SHINE models, and its Cross-Domain gains are significant (\cref{app:eval}).

\section{Conclusion}
\label{sec:conclusion}

In this work, we present \method{}, a meta-trained compiler that writes documents into a fixed-rank adapter through iterative forward-only updates, where the update rule is meta-learned under the same poor pseudo-gradient that is used at deployment. We find that meta-training under this approximate rule succeeds where plugging the same rule into an exact-gradient learner fails, and that \method{} achieves higher document binding than the adapter baselines that we evaluated across in-domain, long-document, and cross-domain benchmarks, with a constant state of 15.3\,MB per document and a peak memory of 7.8\,GiB. In addition, \method{} transfers to an 8B host model from a different family.

\paragraph{Limitations and Future Work.}
First, offline meta-training still backpropagates through a truncated inner loop. Second, multiple forward passes add latency over one-shot hypernetworks. Third, the fixed rank limits how many documents can be written into one memory. Finally, forward-only updates on larger host models remain untested.

\FloatBarrier
\section*{Impact Statement}

This paper presents a method that stores the knowledge in a document in a compact set of weights without test-time backpropagation, which would lower the memory cost of internalizing long documents. Since compiled adapters can reproduce information from their source documents, they should inherit the access controls of these documents. An adapter for a single document can be removed by deleting its content matrix, while a shared adapter that contains several documents may need to be rebuilt to remove one of them. In addition, answers from a compiled adapter cannot be traced back to a passage of the discarded text and may still be wrong, so applications in sensitive domains such as medicine and law should keep the source documents for verification. We foresee no further societal risks beyond those common to language models.

\begingroup
\footnotesize
\setlength{\bibsep}{2.5pt plus 0.5pt}
\begin{multicols}{2}
\bibliography{references}
\bibliographystyle{plainnat}
\end{multicols}
\endgroup

\newpage
\appendix
\crefalias{section}{appendix}
\crefalias{subsection}{appendix}

\section{Forward-Only Pseudo-Gradient Derivation}
\label{app:derivation}

\paragraph{RMSNorm Jacobian.}
Gemma-2 normalizes a hidden state $x\in\mathbb{R}^d$ with $\N(x)=(1+\kappa)\odot x/\rho(x)$, where $\rho(x)=\sqrt{\tfrac{1}{d}\|x\|^2+\epsilon_{\mathrm n}}$, $\epsilon_{\mathrm n}$ is a small constant, and $\kappa$ is a learned gain, while Qwen3 uses the standard form $\kappa\odot x/\rho(x)$ without the offset of one. The Jacobian of the normalization is
\begin{equation}
  J(x)=\frac{\partial\N}{\partial x}
  =\mathrm{diag}(g)\,\frac{1}{\rho}\Big(I-\frac{x x^{\top}}{d\rho^2}\Big),
  \qquad
  J(x)^{\top}v=\frac{1}{\rho}\Big(v'-\frac{x^{\top}v'}{d\rho^2}\,x\Big),
  \quad v'=g\odot v,
\end{equation}
where $g=1+\kappa$ for Gemma-2 and $g=\kappa$ for Qwen3. Computing $J(x)^{\top}v$ costs $O(d)$ per token and uses only $x$ and $\rho(x)$ from the forward pass.

\paragraph{Logit Soft-Capping.}
Gemma-2 caps the final logits with $s=c\tanh(u/c)$ and $c=30$, which introduces the elementwise factor $\partial s/\partial u=1-\tanh^2(u/c)$ before $W_U^\top$ in \cref{eq:top_error}. Qwen3 uses uncapped logits ($s=u$), so this factor is one, and it has no RMSNorm after the feed-forward block, so $J_\ell=I$.

\paragraph{Assembling the Update.}
For each token in a block, the forward pass retains the block output $y_{t,\ell}\in\mathbb{R}^d$ when a normalization follows the feed-forward block, together with the address $a_{t,\ell}=A_\ell^{(k-1)}z_{t,\ell}\in\mathbb{R}^r$. Once the logits of the block are computed, we form $\epsilon_t$ once by \cref{eq:top_error}, transform it in each layer by $J_\ell^\top$, and accumulate $\sum_t w_t \hat g_{t,\ell} a_{t,\ell}^\top$ into a $d\times r$ buffer, after which the activations of the block are discarded. The overhead per token is one shared product with $W_U^\top$, which costs $O(Vd)$ for a vocabulary of size $V$, plus $O(L\,d\,r)$ for the outer products. After all blocks are processed, we solve the rank-$r$ whitening system in \cref{eq:whiten} in FP32 and apply the closed-form Adam update in \cref{eq:update}.

\subsection{Token Weights and Meta-Gradient Truncation}
\label{app:weight_gradient}

The token-weight MLP takes as input the final normalized hidden state at the target position $t+1$, which depends on $B$. Differentiating the weighted document loss gives
\begin{equation}
  G_\ell=\nabla_{B_\ell}\mathcal{L}
  =\frac{1}{N}\sum_t\left[
    w_t\nabla_{B_\ell}\ell_t+\ell_t\nabla_{B_\ell}w_t\right].
  \label{eq:weighted_gradient}
\end{equation}
The exact-gradient baseline uses both terms, while the pseudo-gradient in \cref{eq:pseudo} approximates the first term and uses $w_t$ as a multiplier for each token, which is recomputed at each inner step. To separate the omission of $\ell_t\nabla_{B_\ell}w_t$ from the approximation across layers, we evaluated the exact gradient with $\operatorname{stopgrad}(w_t)$ on the same 2K-step exact-gradient checkpoint over all 776 In-Domain Val documents, and we measured its cosine with the full gradient on 64 documents (\cref{tab:eq11_isolation}). We find that, although the omitted term has a mean relative norm of 0.247, removing it keeps F1 at 59.98 and a cosine of 0.944 with the full gradient, while replacing the backpropagation across layers with the pseudo-gradient accounts for nearly the entire drop to 45.75 F1. During offline meta-training, we differentiate through $\pg$, including the token weights and hidden states, in the last two inner steps. At step~1, we treat $\pg$ as a constant, and at step~2, we keep its dependence on $A^{(1)}$. The paths through $B$, the Adam moments, and $\eta$ are not truncated at any step.

\begin{table}[htbp]
  \caption{Exact gradients with and without the token-weight derivative compared with the pseudo-gradient on the 2K-step exact-gradient checkpoint.}
  \label{tab:eq11_isolation}
  \centering
  \footnotesize
  \setlength{\tabcolsep}{3.0pt}
  \begin{tabularx}{0.94\textwidth}{l *{8}{Y}}
    \toprule
    & \multicolumn{4}{c}{\textbf{In-Domain Val}} & \multicolumn{4}{c}{\textbf{Cosine vs.\ Exact Full}} \\
    \cmidrule(lr){2-5} \cmidrule(lr){6-9}
    Deployment gradient rule & F1 & Mis. & Bind & Prot & Early & Mid & Deep & Mean \\
    \midrule
    Exact full (\cref{eq:weighted_gradient}) & 60.04 & 16.04 & 44.00 & 11.10 & 1.000 & 1.000 & 1.000 & 1.000 \\
    \rowcolor{oursrow}
    Exact w/ $\operatorname{stopgrad}(w_t)$ & 59.98 & 16.55 & 43.42 & 11.19 & 0.972 & 0.973 & 0.880 & 0.944 \\
    Pseudo-gradient (\cref{eq:pseudo}) & 45.75 & 10.57 & 35.17 & 9.53 & 0.023 & 0.068 & 0.398 & 0.154 \\
    \bottomrule
  \end{tabularx}
\end{table}

\subsection{Closed-Form Adam without Backpropagation}
\label{app:adam}

At inner step $k$, we update the first and second moments with elementwise arithmetic on the whitened signal $G_{\mathrm w,\ell}^{(k)}$:
\begin{align}
  m_\ell^{(k)} &= \beta_1 m_\ell^{(k-1)} + (1-\beta_1)G_{\mathrm w,\ell}^{(k)}, &
  v_\ell^{(k)} &= \beta_2 v_\ell^{(k-1)} + (1-\beta_2)\big(G_{\mathrm w,\ell}^{(k)}\big)^{\odot 2}, \\
  \hat m_\ell^{(k)} &= \frac{m_\ell^{(k)}}{1-\beta_1^k}, &
  \hat v_\ell^{(k)} &= \frac{v_\ell^{(k)}}{1-\beta_2^k},
\end{align}
where $\beta_1=0.9$ and $\beta_2=0.95$ are the decay rates, the decoupled weight decay is $\lambda=0.01$, and the moments start at zero for each document. The relative stability constant is $\varepsilon_{\ell,k}=0.01\,\operatorname{RMS}(\operatorname{stopgrad} G_{\mathrm w,\ell}^{(k)})$, where RMS denotes the root mean square, and our implementation replaces a zero denominator with one.

\subsection{Block Accumulation}
\label{app:blocks}

With blocks of 1{,}024 tokens and a stride of 1{,}023, the boundary token shared by adjacent blocks is predicted once in the earlier block and serves as context in the next block. If block $b$ has the mean contribution $\bar G_{b,\ell}^{(k)}=S_{b,\ell}^{(k)}/|T_b|$, where $S_{b,\ell}^{(k)}$ is the weighted sum of its outer products, the pseudo-gradient of the document is $\pg_\ell^{(k)}=\sum_b \frac{|T_b|}{N}\bar G_{b,\ell}^{(k)}$. We update the Adam moments and the content once after all blocks are accumulated, so the nonlinear normalization of Adam acts on the update of the whole document.

\section{Training Details}
\label{app:training}

Our primary host model is the frozen Gemma-2-2B-it \citep{gemmateam2024gemma2}, with rank-128 adapters on all 26 feed-forward down-projections and $K{=}4$ whitened steps. The content $B$ of each document occupies a constant 15.3\,MB in bfloat16 regardless of document length, while the shared keys $A^{(1:4)}$ are stored once. We meta-trained \method{} from scratch with forward-only inner updates on 241K unique documents in 345.7 H800 GPU-hours, compared with roughly 960 H200 GPU-hours reported for D2L, and the matched first-phase model, \method{}-Matched, trained in 185.3 H800 GPU-hours on 181K documents (\cref{app:data}). Our training set corresponds to 7.5\% of the documents and 21.6\% of the raw context tokens of D2L, and to roughly $13\times$ fewer training tokens than the 6B-token pretraining corpus of SHINE. In \cref{sec:scaling8b}, we also evaluate transfer to a different model family on the frozen Qwen3-8B \citep{qwen32025}.

\paragraph{Main Gemma-2-2B Model.}
In each layer, $A_\ell\in\mathbb{R}^{128\times 9216}$ and $B_\ell\in\mathbb{R}^{2304\times 128}$. Across the $L{=}26$ layers, the content $B$ of each document has 7{,}667{,}712 parameters (\textbf{15.34\,MB} in bfloat16), and each shared key set $A^{(k)}$ has 30{,}670{,}848 parameters. The key $A^{(0)}$ is fixed, while $A^{(1:4)}$, $B^{(0)}$, the $26\times 4$ signed step sizes $\eta$, the $26\times 4$ whitening logits $\phi$, and the token-weight MLP, which maps 2{,}304 inputs through 128 hidden units with GELU activation to one output with softplus activation, are meta-learned. Meta-training uses AdamW with a global batch of 64 documents per outer step for 6{,}000 outer updates, which consist of 4{,}000 steps on the stream of unpacked documents and 2{,}000 steps on the mixed stream with 37{,}000 packed presentations of four to eight blocks.

\paragraph{Qwen3-8B Model.}
We transfer the same whitened forward-only procedure without changes to the frozen Qwen3-8B ($L{=}36$, $K{=}4$) at ranks 128 and 256 (\cref{tab:hyperparams}), and we train each model across 16 H800 GPUs for 4K steps on unpacked passages followed by 2K steps of multi-block continuation with cosine annealing at the end of training. At rank 128, training reaches a peak memory of 49.5\,GiB measured by the NVIDIA Management Library (NVML) and takes 36.7 seconds per outer step. \Cref{tab:qwen8b} and \cref{tab:per_source_8b} report the results, where protection stays between 12.9 and 13.7 on In-Domain Val, In-Domain Test, and Cross-Domain. Lowering the protection weight fivefold at 2K steps changes the In-Domain Val and LongBench scores by at most 0.5 F1, and both models reproduce their F1 after being reloaded from BF16 checkpoints.

\paragraph{Transfer from Exact-Gradient Meta-Training.}
During exact-gradient meta-training, the training KL divergence on question answering declines steadily and the F1 under exact-gradient deployment rises to 60.04, yet the F1 under pseudo-gradient deployment stays at 45.75 (\cref{tab:cross}). In addition, starting forward-only meta-training from an exact-gradient checkpoint performs worse than training from scratch on every benchmark (\cref{tab:ablation}).

\begin{table}[htbp]
  \caption{Architecture and meta-training hyperparameters for Gemma-2-2B and Qwen3-8B.}
  \label{tab:hyperparams}
  \centering
  \footnotesize
  \setlength{\tabcolsep}{6.0pt}
  \begin{tabularx}{0.94\textwidth}{L c c}
    \toprule
    Hyperparameter & Gemma-2-2B & Qwen3-8B \\
    \midrule
    Frozen host layers $L$ & 26 & 36 \\
    Model / FFN dim.\ $d / d_{\mathrm{ff}}$ & 2{,}304 / 9{,}216 & 4{,}096 / 12{,}288 \\
    Logit soft-capping / post-FFN norm & $c{=}30$ / yes & none / no \\
    Adapter rank $r$ / inner steps $K$ & 128 / 4 & 128, 256 / 4 \\
    Per-doc content $B$ params / BF16 size & 7.67M / 15.34\,MB & 18.87M / 37.75\,MB; 37.75M / 75.50\,MB \\
    Block length / stride & 1{,}024 / 1{,}023 & 1{,}024 / 1{,}023 \\
    Inner Adam $\beta_1 / \beta_2 / \lambda$ & 0.9 / 0.95 / 0.01 & 0.9 / 0.95 / 0.01 \\
    Whitening bound $\gamma_{\max}$ & 6.0 & 6.0 \\
    Outer batch size & 64 docs & 64 docs \\
    Truncated inner differentiation & last 2 steps & last 2 steps \\
    \bottomrule
  \end{tabularx}
\end{table}

\begin{figure}[htbp]
  \centering
  \includegraphics[width=0.76\textwidth]{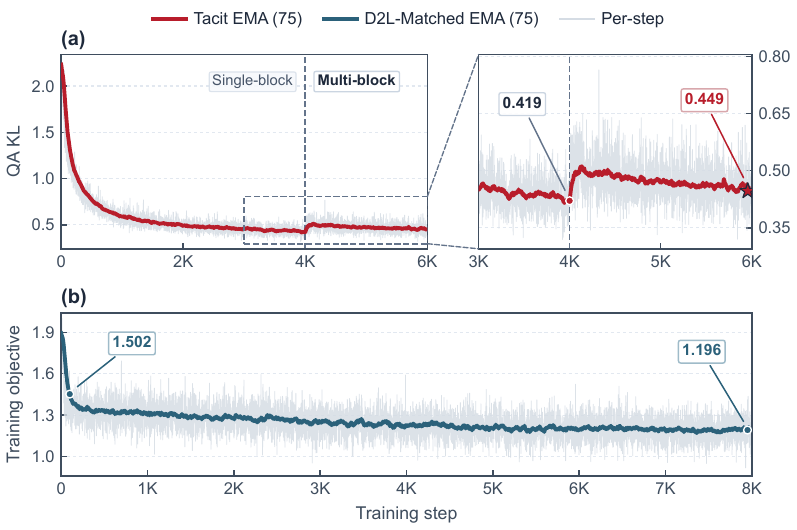}
  \caption{Training curves of (a) \method{}, with the multi-block continuation from step 4{,}000, and (b) D2L-Matched.}
  \label{fig:loss}
\end{figure}

\section{Data Construction and Unified Data Accounting}
\label{app:data}

\begin{table}[htbp]
  \caption{Training data and compute of document-internalization methods.}
  \label{tab:data_audit}
  \centering
  \footnotesize
  \setlength{\tabcolsep}{3.0pt}
  \begin{tabularx}{0.94\textwidth}{l *{6}{R}}
    \toprule
    Method & Unique Docs & Unique Doc--QA & QA Pres. & Unique Raw Tok. & Total Train Tok. & Train GPUh \\
    \midrule
    D2L$^{\star}$ & $\sim$3.2M & -- & -- & $\sim$900M$^{\mathsection}$ & -- & $\sim$960 (H200)$^{\star}$ \\
    SHINE-MQA$^{\ddagger}$ & 484{,}827 & 6{,}587{,}291 & -- & -- & -- & -- (8$\times$A100) \\
    SHINE-1QA$^{\ddagger}$ & 1{,}184{,}867 & 1{,}250{,}708 & -- & -- & -- & -- (8$\times$A100) \\
    \midrule
    D2L-Matched & 181{,}047 & 771{,}253 & 969{,}656 & 135.0M & 224.3M & 49.4 (H800) \\
    \methodbf{}-Matched & 181{,}047 & 771{,}253 & 969{,}656 & 135.0M & 224.3M & 185.3 (H800) \\
    \rowcolor{oursrow}
    \methodbf{} & 241{,}223$^{\dagger}$ & 995{,}113 & 1{,}437{,}433 & 194.8M & 472.1M & 345.7 (H800) \\
    \bottomrule
  \end{tabularx}
  \par\vspace{3pt}
  \begin{minipage}{0.94\textwidth}
    \footnotesize Note: $^{\star}$Official release \citep{charakorn2026doc}, about 5 days on 8 H200 GPUs. $^{\ddagger}$Instruction-tuning stages on 8 A100 GPUs \citep{shine2026}, plus about 6B pretraining tokens. $^{\mathsection}$Raw corpus size. $^{\dagger}$Including 10{,}999 distractor documents.
  \end{minipage}
\end{table}

\Cref{tab:data_audit} compares the training data of each method in separately labeled units. To match the single-pass accounting of the raw corpus in the official D2L release, we tokenized each unique source document once with the Gemma-2 tokenizer, without truncation, question prompts, or repeated exposure. With this accounting, \method{}-Matched covers 135.0M unique raw document tokens, which is 15.0\% of the 900M-token corpus reported for D2L, and the full \method{} covers 194.8M unique raw document tokens, which consist of 180.3M tokens in 230{,}224 target documents and 14.5M tokens in 10{,}999 documents used only as distractors, for a total of 21.6\%. Counting every presented document, prompt, and supervised answer token across outer steps gives 224.3M tokens for both D2L-Matched and \method{}-Matched (174.1M document, 41.0M prompt, and 9.2M answer tokens), and 472.1M tokens for \method{} (397.7M document, 60.8M prompt, and 13.6M answer tokens). D2L-Matched used 49.4 H800 GPU-hours up to its selected checkpoint at 256K presentations and 93.8 GPU-hours up to 512K presentations, while \method{}-Matched used 185.3 GPU-hours and \method{} used 345.7 GPU-hours, of which 160.4 were spent on the continuation phase. The SHINE counts describe separate instruction-tuning stages in addition to about 6B pretraining tokens, and CLIK reports 9.67M FineWeb-Edu passages and 10.3K to 39.1K GPU-hours \citep{zhong2026clik}. We used public QA training splits and other public text corpora, including multi-block contexts constructed from these sources, and screened for document- and paragraph-level overlap with evaluation data. For offline meta-training only, the frozen host model generated the teacher answers greedily with the document in context, up to 256 tokens, and we stored the next-token distributions of the teacher for KL supervision.

\section{Evaluation Protocol and Complete Per-Source Results}
\label{app:eval}

\paragraph{Panels.}
\Cref{tab:eval_panels} summarizes the four evaluation panels. In-Domain Test excludes the separate multi-hop subset, and we fixed the split and the model weights before the single final evaluation.

\begin{table}[htbp]
  \caption{Evaluation panels and their sources.}
  \label{tab:eval_panels}
  \centering
  \footnotesize
  \setlength{\tabcolsep}{6.0pt}
  \begin{tabularx}{0.94\textwidth}{l L r r}
    \toprule
    Panel & Source tasks and question breakdown & Docs & Questions \\
    \midrule
    In-Domain Val & NQ 329, TriviaQA RC 352, Quoref 849 & 776 & 1{,}530 \\
    In-Domain Test & NQ 665, TriviaQA RC 716, Quoref 911 & 1{,}397 & 2{,}292 \\
    LongBench & NarrativeQA 84, Qasper 94, MultiFieldQA-en 68, HotpotQA 78 & 209 & 324 \\
    Cross-Domain & COVID-QA 361, FairytaleQA 960, CUAD 530 & 1{,}212 & 1{,}851 \\
    \bottomrule
  \end{tabularx}
\end{table}

\paragraph{Metrics.}
We compute all F1 scores against the gold answers of each benchmark and not against the outputs of the open-book teacher. The short-document and cross-domain tasks use the normalized token F1 of SQuAD, and LongBench uses its standard bag-of-words F1. For \emph{mismatched} F1, we paired each document with a fixed donor document from the same source, from a different article or group where applicable, and answered its questions with the adapter of the donor. \emph{Binding} is the difference between correct and mismatched F1, and \emph{protection} is the F1 on unrelated questions answered with the compiled adapter attached. LongBench has no protection probe.

\begin{table}[htbp]
  \caption{Results for each source on In-Domain Val.}
  \label{tab:per_source_id}
  \centering
  \footnotesize
  \setlength{\tabcolsep}{4.0pt}
  \begin{tabularx}{0.94\textwidth}{l *{6}{Y}}
    \toprule
    & \multicolumn{2}{c}{NQ} & \multicolumn{2}{c}{TriviaQA RC} & \multicolumn{2}{c}{Quoref} \\
    \cmidrule(lr){2-3} \cmidrule(lr){4-5} \cmidrule(lr){6-7}
    Method & F1 & Bind & F1 & Bind & F1 & Bind \\
    \midrule
    Base & 23.6 & 0.0 & 54.1 & 0.0 & 7.6 & 0.0 \\
    8K ICL & 77.4 & 62.7 & 79.7 & 29.2 & 78.5 & 75.3 \\
    \midrule
    D2L & \textbf{69.6} & \textbf{62.9} & 58.8 & 29.0 & 34.3 & 32.9 \\
    SHINE-1QA$^\star$ & 63.0 & 47.1 & \textbf{70.4} & 22.0 & 43.3 & 41.1 \\
    SHINE-MQA$^\star$ & 65.4 & 56.5 & 63.5 & 24.8 & 39.9 & 37.9 \\
    D2L-Matched & 29.4 & 4.6 & 53.8 & 3.0 & 10.5 & 4.4 \\
    \methodbf{}-Matched & 65.2 & 55.7 & 66.5 & 27.2 & 43.0 & 41.2 \\
    \rowcolor{oursrow}
    \methodbf{} & 63.9 & 56.2 & 67.8 & 28.5 & 45.3 & 43.4 \\
    \midrule
    Long unpacked & 65.7 & 58.9 & 67.2 & \textbf{29.1} & \textbf{45.9} & \textbf{44.2} \\
    EG warm & 65.1 & 55.4 & 65.8 & 28.3 & 43.1 & 41.7 \\
    $K{=}6$ steps & 64.1 & 52.9 & 66.7 & 28.1 & 40.4 & 38.6 \\
    \bottomrule
  \end{tabularx}
\end{table}

\begin{table}[htbp]
  \caption{Zero-shot results for each LongBench task.}
  \label{tab:per_source_lb}
  \centering
  \footnotesize
  \setlength{\tabcolsep}{3.2pt}
  \begin{tabularx}{0.94\textwidth}{l *{8}{Y}}
    \toprule
    & \multicolumn{2}{c}{NarrativeQA} & \multicolumn{2}{c}{Qasper} & \multicolumn{2}{c}{MultiFieldQA} & \multicolumn{2}{c}{HotpotQA} \\
    \cmidrule(lr){2-3} \cmidrule(lr){4-5} \cmidrule(lr){6-7} \cmidrule(lr){8-9}
    Method & F1 & Bind & F1 & Bind & F1 & Bind & F1 & Bind \\
    \midrule
    Base & 8.7 & 0.0 & 12.5 & 0.0 & 12.2 & 0.0 & 24.3 & 0.0 \\
    8K ICL & 21.6 & 13.6 & 40.0 & 25.6 & 39.5 & 25.7 & 38.7 & 16.4 \\
    \midrule
    D2L & 6.0 & 0.4 & 18.9 & 6.1 & 21.7 & 12.2 & 22.6 & 5.7 \\
    SHINE-1QA$^\star$ & 16.2 & 8.1 & 19.3 & 7.4 & 18.8 & 11.7 & 41.0 & 18.5 \\
    SHINE-MQA$^\star$ & 11.5 & 4.5 & 20.8 & 6.1 & 19.1 & 7.2 & 28.4 & 13.2 \\
    D2L-Matched & 5.7 & $-$2.8 & 13.0 & 0.5 & 12.0 & $-$1.7 & 23.9 & 6.5 \\
    \methodbf{}-Matched & 16.0 & 7.3 & \textbf{25.8} & 11.8 & \textbf{24.2} & 13.2 & \textbf{42.0} & \textbf{23.1} \\
    \rowcolor{oursrow}
    \methodbf{} & 17.5 & 9.0 & 25.1 & \textbf{12.0} & 24.0 & \textbf{14.7} & 39.0 & 20.1 \\
    \midrule
    Long unpacked & \textbf{18.3} & \textbf{11.5} & 24.5 & 11.6 & 21.8 & 9.6 & 35.2 & 13.2 \\
    EG warm & 12.3 & 3.4 & 22.9 & 11.2 & 19.2 & 8.5 & 33.0 & 15.3 \\
    $K{=}6$ steps & 11.0 & 1.0 & 23.4 & 10.8 & 22.1 & 11.5 & 37.9 & 20.0 \\
    \bottomrule
  \end{tabularx}
\end{table}

\begin{table}[htbp]
  \caption{Zero-shot results for each Cross-Domain benchmark.}
  \label{tab:per_source_ood}
  \centering
  \footnotesize
  \setlength{\tabcolsep}{4.0pt}
  \begin{tabularx}{0.94\textwidth}{l *{6}{Y}}
    \toprule
    & \multicolumn{2}{c}{COVID-QA} & \multicolumn{2}{c}{FairytaleQA} & \multicolumn{2}{c}{CUAD} \\
    \cmidrule(lr){2-3} \cmidrule(lr){4-5} \cmidrule(lr){6-7}
    Method & F1 & Bind & F1 & Bind & F1 & Bind \\
    \midrule
    Base & 14.3 & 0.0 & 5.5 & 0.0 & 0.7 & 0.0 \\
    8K ICL & 55.2 & 43.9 & 71.6 & 68.4 & 74.7 & 61.6 \\
    \midrule
    D2L & 26.6 & 15.3 & \textbf{57.7} & \textbf{53.4} & 41.5 & 29.6 \\
    SHINE-1QA$^\star$ & 24.0 & 12.9 & 42.9 & 37.0 & 48.5 & 36.5 \\
    SHINE-MQA$^\star$ & 23.2 & 13.8 & 46.6 & 41.7 & 37.9 & 28.0 \\
    D2L-Matched & 19.2 & 0.4 & 10.1 & 0.6 & 3.8 & $-$0.2 \\
    \methodbf{}-Matched & 28.8 & 16.9 & 49.4 & 45.2 & 45.7 & 33.4 \\
    \rowcolor{oursrow}
    \methodbf{} & \textbf{30.9} & \textbf{18.9} & 49.5 & 45.5 & \textbf{49.8} & \textbf{38.0} \\
    \midrule
    Long unpacked & 29.6 & 17.7 & 50.7 & 46.7 & 46.3 & 33.5 \\
    EG warm & 30.2 & 17.9 & 48.5 & 44.4 & 45.2 & 32.9 \\
    $K{=}6$ steps & 27.3 & 14.5 & 45.8 & 41.7 & 42.6 & 31.5 \\
    \bottomrule
  \end{tabularx}
\end{table}

\begin{table}[htbp]
  \caption{Protection on unrelated closed-book questions.}
  \label{tab:protection}
  \centering
  \footnotesize
  \setlength{\tabcolsep}{2.8pt}
  \begin{tabularx}{0.94\textwidth}{l *{9}{Y}}
    \toprule
    & \multicolumn{4}{c}{In-Domain Val} & Test & \multicolumn{4}{c}{Cross-Domain} \\
    \cmidrule(lr){2-5} \cmidrule(lr){6-6} \cmidrule(lr){7-10}
    Method & Macro & NQ & TrivQA & Quoref & Macro & Macro & COVID & Fairy. & CUAD \\
    \midrule
    Base & 11.9 & 12.1 & 12.0 & 11.6 & 12.1 & 10.5 & 8.1 & 12.5 & 11.0 \\
    \midrule
    D2L & 7.8 & 8.5 & 7.7 & 7.1 & 7.8 & 7.3 & 6.3 & 7.4 & 8.2 \\
    SHINE-1QA$^\star$ & 12.9 & 14.3 & 12.0 & 12.3 & 13.1 & 12.8 & 14.0 & 12.0 & 12.6 \\
    SHINE-MQA$^\star$ & 11.9 & 12.6 & 11.2 & 12.1 & 12.1 & 10.5 & 10.1 & 8.7 & 12.7 \\
    D2L-Matched & 14.4 & 14.9 & 14.8 & 13.5 & 14.4 & 12.7 & 13.2 & 11.0 & 13.9 \\
    \methodbf{}-Matched & 11.3 & 10.7 & 11.9 & 11.2 & 11.4 & 12.2 & 11.0 & 12.5 & 12.9 \\
    \rowcolor{oursrow}
    \methodbf{} & 11.2 & 10.3 & 12.2 & 11.3 & 11.7 & 12.6 & 12.3 & 12.4 & 13.1 \\
    \midrule
    Long unpacked & 10.9 & 10.2 & 11.7 & 10.8 & -- & 12.0 & 11.2 & 12.2 & 12.7 \\
    EG warm & 11.4 & 10.9 & 12.0 & 11.3 & -- & 11.7 & 10.5 & 12.9 & 11.6 \\
    $K{=}6$ steps & 11.2 & 10.5 & 12.1 & 10.9 & -- & 11.6 & 10.4 & 12.4 & 11.9 \\
    \bottomrule
  \end{tabularx}
\end{table}

\begin{table}[htbp]
  \caption{Ablation studies on the 2B host model.}
  \label{tab:ablation}
  \centering
  \footnotesize
  \setlength{\tabcolsep}{3.2pt}
  \begin{minipage}[t]{0.46\textwidth}
    \vspace{0pt}
    \centering
    \textbf{(a) Deployment ablations with fixed meta-trained weights}\par\vspace{3pt}
    \begin{tabularx}{\linewidth}{l *{4}{Y}}
      \toprule
      & \multicolumn{2}{c}{In-Domain Val} & \multicolumn{2}{c}{LongBench} \\
      \cmidrule(lr){2-3} \cmidrule(lr){4-5}
      Condition & F1 & Bind & F1 & Bind \\
      \midrule
      \rowcolor{oursrow}
      Full, $K{=}4$ & \textbf{58.97} & \textbf{42.71} & \textbf{26.39} & \textbf{13.96} \\
      First block & 57.54 & 41.59 & 19.66 & 9.22 \\
      Open-loop & 49.47 & 38.23 & 19.44 & 10.10 \\
      Trunc.\ $K{=}3$ & 37.78 & 33.88 & 16.14 & 8.93 \\
      Trunc.\ $K{=}2$ & 36.22 & 29.36 & 12.99 & 4.26 \\
      Trunc.\ $K{=}1$ & 22.82 & 2.38 & 12.20 & 0.41 \\
      Static $B^{(0)}$ & 21.74 & 0.00 & 12.37 & 0.00 \\
      No whiten. & 1.39 & 1.29 & 0.27 & $-$0.06 \\
      \bottomrule
    \end{tabularx}
  \end{minipage}\hfill
  \begin{minipage}[t]{0.46\textwidth}
    \vspace{0pt}
    \centering
    \textbf{(b) Meta-training ablations retrained for 2K steps}\par\vspace{3pt}
    \begin{tabularx}{\linewidth}{l *{4}{Y}}
      \toprule
      & \multicolumn{2}{c}{F1} & \multicolumn{2}{c}{LongBench} \\
      \cmidrule(lr){2-3} \cmidrule(lr){4-5}
      Variant & In-Dom. & Cross-Dom. & F1 & Bind \\
      \midrule
      Shuffled error & 44.07 & 21.45 & 18.36 & 4.87 \\
      Activation only & 45.16 & 23.40 & 20.22 & 4.17 \\
      $K{=}1$ retrain & 51.28 & 29.05 & 19.30 & 6.58 \\
      No whiten. & 52.68 & 33.79 & 21.87 & 8.08 \\
      Open-loop & 51.72 & 34.12 & 21.78 & 8.97 \\
      Rank $r{=}64$ & 53.86 & 35.30 & 20.20 & 6.10 \\
      $K{=}2$ retrain & 53.91 & 36.23 & 24.46 & 11.84 \\
      Uniform $w_t$ & 53.88 & 37.77 & 24.30 & 12.12 \\
      Tied keys & 54.87 & 36.85 & 23.18 & 11.36 \\
      Seed 2 & 55.01 & 37.95 & 23.63 & 11.49 \\
      \rowcolor{oursrow}
      $K{=}4$ anchor & \textbf{55.13} & \textbf{39.10} & \textbf{25.30} & \textbf{13.24} \\
      \bottomrule
    \end{tabularx}
  \end{minipage}

  \vspace{8pt}
  \textbf{(c) Variants of the full training procedure}\par\vspace{3pt}
    \begin{tabularx}{0.72\textwidth}{l *{4}{Y}}
      \toprule
      & \multicolumn{2}{c}{F1} & \multicolumn{2}{c}{LongBench} \\
      \cmidrule(lr){2-3} \cmidrule(lr){4-5}
      Variant & In-Dom. & Cross-Dom. & F1 & Bind \\
      \midrule
      \rowcolor{oursrow}
      \methodbf{} (6K) & 58.97 & \textbf{43.37} & 26.39 & \textbf{13.96} \\
      Seed 2 (6K) & 58.71 & 43.15 & 24.50 & 12.17 \\
      No packing$^{\dagger}$ (4K) & 58.24 & 41.32 & \textbf{27.01} & 13.86 \\
      Long unpacked$^{\ddagger}$ (8K) & \textbf{59.62} & 42.21 & 24.95 & 11.50 \\
      EG warm$^{\mathsection}$ (8K) & 58.02 & 41.29 & 21.88 & 9.59 \\
      $K{=}6$ inner steps (8K) & 57.08 & 38.56 & 23.60 & 10.81 \\
      \bottomrule
    \end{tabularx}

  \par\vspace{4pt}
  \begin{minipage}{0.94\textwidth}
    \footnotesize Note: $^{\dagger}$Before the multi-block continuation. $^{\ddagger}$Extended continuation on unpacked passages. $^{\mathsection}$Warm start from an exact-gradient checkpoint.
  \end{minipage}
\end{table}

\begin{table}[htbp]
  \caption{All four metrics on In-Domain Val for the deployment ablations in \cref{tab:ablation}(a).}
  \label{tab:ablation_full}
  \centering
  \footnotesize
  \setlength{\tabcolsep}{5.0pt}
  \begin{tabularx}{0.94\textwidth}{L *{4}{Y}}
    \toprule
    Condition & Correct F1 & Mismatched F1 & Binding & Protection \\
    \midrule
    \rowcolor{oursrow}
    Full, $K{=}4$ & \textbf{58.97} & 16.26 & \textbf{42.71} & 11.24 \\
    First block & 57.54 & 15.96 & 41.59 & 11.10 \\
    Open-loop & 49.47 & 11.24 & 38.23 & 8.02 \\
    Trunc.\ $K{=}3$ & 37.78 & 3.90 & 33.88 & 2.25 \\
    Trunc.\ $K{=}2$ & 36.22 & 6.86 & 29.36 & 4.86 \\
    Trunc.\ $K{=}1$ & 22.82 & 20.44 & 2.38 & 11.92 \\
    Static $B^{(0)}$ & 21.74 & 21.74 & 0.00 & 15.43 \\
    No whiten. & 1.39 & 0.10 & 1.29 & 0.08 \\
    \bottomrule
  \end{tabularx}
\end{table}

In \cref{tab:ablation_full}, we observe that the intermediate steps $K{=}2$ and $K{=}3$ lower protection temporarily, and that the supervised final step $K{=}4$ restores it together with the highest binding.

\begin{table}[htbp]
  \caption{Results for each source on In-Domain Test, evaluated once.}
  \label{tab:per_source_test}
  \centering
  \footnotesize
  \setlength{\tabcolsep}{4.0pt}
  \begin{tabularx}{0.94\textwidth}{l *{6}{Y}}
    \toprule
    & \multicolumn{2}{c}{NQ} & \multicolumn{2}{c}{TriviaQA RC} & \multicolumn{2}{c}{Quoref} \\
    \cmidrule(lr){2-3} \cmidrule(lr){4-5} \cmidrule(lr){6-7}
    Method & F1 & Bind & F1 & Bind & F1 & Bind \\
    \midrule
    Base & 23.3 & 0.0 & 50.0 & 0.0 & 3.9 & 0.0 \\
    8K ICL & 77.6 & 62.3 & 74.2 & 29.7 & 76.9 & 74.0 \\
    \midrule
    D2L & \textbf{67.1} & \textbf{60.5} & 47.1 & 22.8 & 30.1 & 29.1 \\
    SHINE-1QA$^\star$ & 61.6 & 46.8 & \textbf{63.9} & 27.9 & 43.5 & 41.0 \\
    SHINE-MQA$^\star$ & 60.1 & 51.2 & 59.3 & 30.3 & 34.9 & 32.3 \\
    D2L-Matched & 25.9 & 3.7 & 45.6 & 1.1 & 6.1 & 2.9 \\
    \methodbf{}-Matched & 60.6 & 53.0 & 61.2 & \textbf{31.4} & \textbf{44.7} & \textbf{43.2} \\
    \rowcolor{oursrow}
    \methodbf{} & 61.5 & 54.1 & 61.6 & 31.2 & 43.9 & 42.3 \\
    \bottomrule
  \end{tabularx}
\end{table}

\begin{table}[htbp]
  \caption{LongBench results by document length in Gemma-2 tokens, with the numbers of documents and questions in each header.}
  \label{tab:lb_length}
  \centering
  \footnotesize
  \setlength{\tabcolsep}{3.2pt}
  \begin{tabularx}{0.94\textwidth}{l *{8}{Y}}
    \toprule
    & \multicolumn{2}{c}{$<$4K (40/58)}
    & \multicolumn{2}{c}{4K--8K (66/84)}
    & \multicolumn{2}{c}{8K--16K (77/115)}
    & \multicolumn{2}{c}{$>$16K (26/67)} \\
    \cmidrule(lr){2-3} \cmidrule(lr){4-5} \cmidrule(lr){6-7} \cmidrule(lr){8-9}
    Method & F1 & Bind & F1 & Bind & F1 & Bind & F1 & Bind \\
    \midrule
    Base & 13.6 & 0.0 & 11.9 & 0.0 & 19.7 & 0.0 & 8.8 & 0.0 \\
    8K ICL & 45.5 & 28.1 & 36.6 & 24.4 & 35.4 & 17.3 & 22.4 & 13.5 \\
    \midrule
    D2L & 24.6 & 11.3 & 15.5 & 7.0 & 20.2 & 4.9 & 6.9 & 1.0 \\
    SHINE-1QA$^\star$ & 20.5 & 7.7 & 21.5 & 15.2 & 29.4 & 12.0 & \textbf{18.8} & 7.6 \\
    SHINE-MQA$^\star$ & 21.5 & 5.2 & 19.7 & 8.8 & 21.6 & 7.9 & 15.6 & 7.6 \\
    \methodbf{}-Matched & \textbf{29.3} & \textbf{15.4} & \textbf{25.3} & 14.4 & \textbf{32.4} & \textbf{15.2} & 17.1 & 8.5 \\
    \rowcolor{oursrow}
    \methodbf{} & 29.1 & 15.3 & 24.2 & \textbf{16.3} & 31.2 & 13.3 & 17.8 & \textbf{10.1} \\
    \bottomrule
  \end{tabularx}
\end{table}

\begin{figure}[htbp]
  \centering
  \includegraphics[width=0.76\textwidth]{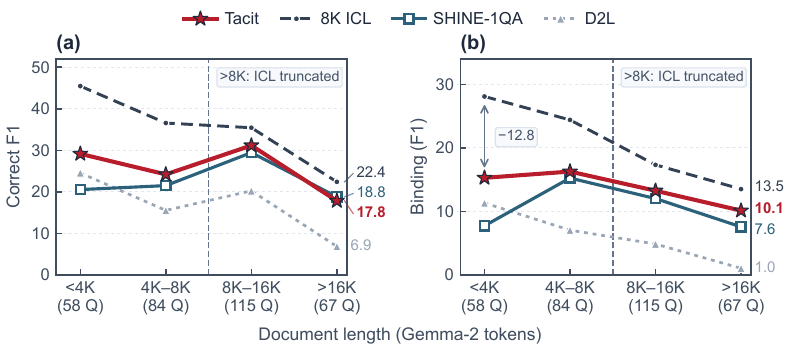}
  \caption{LongBench (a) correct F1 and (b) binding by document length, with question counts in parentheses.}
  \label{fig:lb_length}
\end{figure}

In \cref{tab:lb_length} and \cref{fig:lb_length}, we observe that above 16K tokens the F1 of truncated ICL drops to 22.4 and the binding of D2L falls to 1.0, while \method{} retains a binding of 10.1.

\begin{table}[htbp]
  \caption{Results for each source on Qwen3-8B.}
  \label{tab:per_source_8b}
  \centering
  \footnotesize
  \renewcommand{\arraystretch}{0.92}
  \setlength{\tabcolsep}{3.2pt}
  \begin{tabularx}{0.94\textwidth}{l *{8}{Y}}
    \toprule
    & \multicolumn{2}{c}{NQ} & \multicolumn{2}{c}{TrivQA} & \multicolumn{2}{c}{Quoref} & \multicolumn{2}{c}{ID Macro} \\
    \cmidrule(lr){2-3} \cmidrule(lr){4-5} \cmidrule(lr){6-7} \cmidrule(lr){8-9}
    Method (Qwen3-8B) & F1 & Bind & F1 & Bind & F1 & Bind & F1 & Bind \\
    \midrule
    Base & 26.1 & 0.0 & 57.1 & 0.0 & 8.3 & 0.0 & 30.5 & 0.0 \\
    8K ICL & 81.0 & 63.9 & 76.2 & 33.5 & 79.0 & 77.9 & 78.8 & 58.4 \\
    \midrule
    SHINE-1QA & 63.0 & 47.1 & \textbf{70.4} & 22.0 & \textbf{43.3} & \textbf{41.1} & \textbf{58.9} & 36.7 \\
    SHINE-MQA & \textbf{65.4} & \textbf{56.5} & 63.5 & 24.8 & 39.9 & 37.9 & 56.3 & \textbf{39.7} \\
    \methodbf{}, $r{=}128$, 6K & 56.5 & 44.5 & 64.9 & 24.0 & 39.4 & 37.0 & 53.6 & 35.2 \\
    \rowcolor{oursrow}
    \methodbf{}, $r{=}256$, 6K & 59.8 & 47.2 & 69.0 & \textbf{29.4} & 39.7 & 37.2 & 56.2 & 37.9 \\
    \midrule
    & \multicolumn{2}{c}{NQ (Test)} & \multicolumn{2}{c}{TrivQA (Test)} & \multicolumn{2}{c}{Quoref (Test)} & \multicolumn{2}{c}{Test Macro} \\
    \cmidrule(lr){2-3} \cmidrule(lr){4-5} \cmidrule(lr){6-7} \cmidrule(lr){8-9}
    Base & 25.4 & 0.0 & 50.7 & 0.0 & 5.1 & 0.0 & 27.0 & 0.0 \\
    8K ICL & 80.3 & 64.9 & 78.2 & 40.6 & 79.7 & 78.8 & 79.4 & 61.4 \\
    \midrule
    SHINE-1QA & \textbf{61.6} & 46.8 & \textbf{63.9} & 27.9 & \textbf{43.5} & \textbf{41.0} & \textbf{56.3} & 38.6 \\
    SHINE-MQA & 60.1 & \textbf{51.2} & 59.3 & 30.3 & 34.9 & 32.3 & 51.4 & 37.9 \\
    \methodbf{}, $r{=}128$, 6K & 53.9 & 41.6 & 59.7 & 28.4 & 39.4 & 36.2 & 51.0 & 35.4 \\
    \rowcolor{oursrow}
    \methodbf{}, $r{=}256$, 6K & 59.5 & 50.4 & 61.8 & \textbf{32.7} & 40.1 & 38.4 & 53.8 & \textbf{40.5} \\
    \midrule
    & \multicolumn{2}{c}{NarrQA} & \multicolumn{2}{c}{Qasper} & \multicolumn{2}{c}{MultiFQA} & \multicolumn{2}{c}{HotpotQA} \\
    \cmidrule(lr){2-3} \cmidrule(lr){4-5} \cmidrule(lr){6-7} \cmidrule(lr){8-9}
    Base & 8.5 & 0.0 & 17.9 & 0.0 & 15.4 & 0.0 & 25.7 & 0.0 \\
    8K ICL & 25.8 & 21.6 & 44.5 & 33.4 & 51.0 & 41.7 & 53.6 & 38.7 \\
    \midrule
    SHINE-1QA & \textbf{16.2} & \textbf{8.1} & 19.3 & 7.4 & 18.8 & \textbf{11.7} & \textbf{41.0} & \textbf{18.5} \\
    SHINE-MQA & 11.5 & 4.5 & 20.8 & 6.1 & 19.1 & 7.2 & 28.4 & 13.2 \\
    \methodbf{}, $r{=}128$, 6K & 13.1 & 4.0 & \textbf{22.4} & \textbf{9.5} & \textbf{24.2} & 9.8 & 37.5 & 12.4 \\
    \rowcolor{oursrow}
    \methodbf{}, $r{=}256$, 6K & 13.2 & 4.6 & 22.1 & 9.0 & 23.9 & 9.6 & 38.7 & 15.7 \\
    \midrule
    & \multicolumn{2}{c}{COVID-QA} & \multicolumn{2}{c}{FairytaleQA} & \multicolumn{2}{c}{CUAD} & \multicolumn{2}{c}{Macro} \\
    \cmidrule(lr){2-3} \cmidrule(lr){4-5} \cmidrule(lr){6-7} \cmidrule(lr){8-9}
    Base & 18.7 & 0.0 & 7.2 & 0.0 & 3.0 & 0.0 & 9.6 & 0.0 \\
    8K ICL & 59.5 & 49.8 & 73.8 & 70.7 & 74.3 & 61.9 & 69.2 & 60.8 \\
    \midrule
    SHINE-1QA & 24.0 & 12.9 & 42.9 & 37.0 & 48.5 & 36.5 & 38.5 & 28.8 \\
    SHINE-MQA & 23.2 & 13.8 & 46.6 & 41.7 & 37.9 & 28.0 & 35.9 & 27.8 \\
    \methodbf{}, $r{=}128$, 6K & 32.3 & 17.3 & 46.2 & 41.6 & 44.0 & 36.0 & 40.8 & 31.6 \\
    \rowcolor{oursrow}
    \methodbf{}, $r{=}256$, 6K & \textbf{34.1} & \textbf{20.9} & \textbf{48.5} & \textbf{43.3} & \textbf{52.6} & \textbf{44.3} & \textbf{45.1} & \textbf{36.2} \\
    \bottomrule
  \end{tabularx}
\end{table}

\paragraph{Paired Statistical Significance.}
To quantify the uncertainty from sampling questions, we ran 10{,}000 paired bootstrap resamples and two-sided paired permutation tests with random sign changes on the three public panels (In-Domain Val, LongBench, and Cross-Domain), after we verified that the archived predictions reproduce \cref{tab:main} and \cref{tab:qwen8b} to within $10^{-6}$ on all 10 public sources. \Cref{tab:significance} reports the results, where our primary analysis resamples documents and a sensitivity analysis resamples questions, and we adjust the $p$-values with the Holm method across 12 comparisons on Gemma-2-2B and across 6 comparisons for each baseline on Qwen3-8B. On Gemma-2-2B, we find that six of the twelve primary differences remain significant after adjustment, while the interval of the Cross-Domain difference against D2L includes zero, since \method{} leads on CUAD and COVID-QA but trails on FairytaleQA. In secondary comparisons, \method{} is also significantly better than SHINE-MQA on LongBench and Cross-Domain and than \method{}-Matched on Cross-Domain. On Qwen3-8B, the Cross-Domain gains of \method{} over both SHINE checkpoints remain significant after adjustment, and its gains in the average over the three panels are significant without adjustment in binding over SHINE-1QA and in both F1 and binding over SHINE-MQA.

\begin{table}[htbp]
  \caption{Paired significance tests on the three public panels.}
  \label{tab:significance}
  \centering
  \scriptsize
  \renewcommand{\arraystretch}{0.92}
  \setlength{\tabcolsep}{3.8pt}
  \begin{tabular}{ll l cc cc}
    \toprule
    & & & \multicolumn{2}{c}{\textbf{Correct F1}} & \multicolumn{2}{c}{\textbf{Binding}} \\
    \cmidrule(lr){4-5} \cmidrule(lr){6-7}
    Panel (Q / Docs) & Comparator & Granularity & $\Delta$ [95\% CI] & $p$ / $p_{\mathrm{Holm}}$ & $\Delta$ [95\% CI] & $p$ / $p_{\mathrm{Holm}}$ \\
    \midrule
    \multicolumn{7}{l}{\emph{A. Primary Gemma-2-2B \method{} vs.\ D2L and SHINE-1QA (12-endpoint Holm family)}} \\
    \cmidrule(lr){1-7}
    \multirow{4}{*}{In-Domain Val (1{,}530 / 776)}
      & \multirow{2}{*}{vs.\ D2L}
        & Doc.\ clust. & $+4.73$ [$+1.76$, $+7.76$] & 0.0048 / \textbf{0.0336} & $+1.10$ [$-2.31$, $+4.53$] & 0.5424 / 1.0000 \\
      & & Q-paired & $+4.73$ [$+2.10$, $+7.39$] & 0.0014 / \textbf{0.0098} & $+1.10$ [$-2.06$, $+4.24$] & 0.4941 / 0.9881 \\
    \cmidrule(lr){2-7}
      & \multirow{2}{*}{vs.\ SHINE-1QA}
        & Doc.\ clust. & $+0.08$ [$-3.14$, $+3.24$] & 0.9629 / 1.0000 & $+5.97$ [$+2.42$, $+9.48$] & 0.0010 / \textbf{0.0081} \\
      & & Q-paired & $+0.08$ [$-2.50$, $+2.71$] & 0.9547 / 0.9881 & $+5.97$ [$+2.89$, $+9.07$] & 0.0002 / \textbf{0.0020} \\
    \midrule
    \multirow{4}{*}{LongBench (324 / 209)}
      & \multirow{2}{*}{vs.\ D2L}
        & Doc.\ clust. & $+9.10$ [$+5.12$, $+13.19$] & 0.0001 / \textbf{0.0012} & $+7.87$ [$+3.70$, $+12.13$] & 0.0009 / \textbf{0.0081} \\
      & & Q-paired & $+9.10$ [$+5.20$, $+13.01$] & 0.0002 / \textbf{0.0020} & $+7.87$ [$+3.78$, $+12.08$] & 0.0002 / \textbf{0.0020} \\
    \cmidrule(lr){2-7}
      & \multirow{2}{*}{vs.\ SHINE-1QA}
        & Doc.\ clust. & $+2.59$ [$-0.87$, $+6.06$] & 0.1532 / 0.7659 & $+2.53$ [$-0.99$, $+6.10$] & 0.1717 / 0.7659 \\
      & & Q-paired & $+2.59$ [$-0.81$, $+6.14$] & 0.1468 / 0.7339 & $+2.53$ [$-1.12$, $+6.20$] & 0.1822 / 0.7339 \\
    \midrule
    \multirow{4}{*}{Cross-Domain (1{,}851 / 1{,}212)}
      & \multirow{2}{*}{vs.\ D2L}
        & Doc.\ clust. & $+1.44$ [$-0.34$, $+3.20$] & 0.1171 / 0.7025 & $+1.36$ [$-0.61$, $+3.37$] & 0.1892 / 0.7659 \\
      & & Q-paired & $+1.44$ [$-0.36$, $+3.20$] & 0.1104 / 0.6623 & $+1.36$ [$-0.69$, $+3.33$] & 0.1883 / 0.7339 \\
    \cmidrule(lr){2-7}
      & \multirow{2}{*}{vs.\ SHINE-1QA}
        & Doc.\ clust. & $+4.92$ [$+2.87$, $+6.96$] & 0.0001 / \textbf{0.0012} & $+5.34$ [$+3.23$, $+7.42$] & 0.0001 / \textbf{0.0012} \\
      & & Q-paired & $+4.92$ [$+3.02$, $+6.85$] & 0.0001 / \textbf{0.0012} & $+5.34$ [$+3.28$, $+7.36$] & 0.0001 / \textbf{0.0012} \\
    \midrule
    \multicolumn{7}{l}{\emph{B. Host-matched Qwen3-8B \method{} ($r{=}256$, 6K) vs.\ SHINE (document-clustered; 6-endpoint Holm per baseline)}} \\
    \cmidrule(lr){1-7}
    \multirow{2}{*}{Cross-Domain (1{,}851 / 1{,}212)}
      & vs.\ SHINE-1QA & Doc.\ clust. & $+6.61$ [$+4.51$, $+8.73$] & 0.0001 / \textbf{0.0006} & $+7.37$ [$+5.22$, $+9.54$] & 0.0001 / \textbf{0.0006} \\
      & vs.\ SHINE-MQA & Doc.\ clust. & $+9.15$ [$+7.24$, $+11.09$] & 0.0001 / \textbf{0.0006} & $+8.33$ [$+6.29$, $+10.37$] & 0.0001 / \textbf{0.0006} \\
    \cmidrule(lr){1-7}
    \multirow{2}{*}{Three-Panel Average}
      & vs.\ SHINE-1QA & Doc.\ clust. & $+1.51$ [$-0.03$, $+3.04$] & 0.0624 / -- & $+2.28$ [$+0.47$, $+4.02$] & \textbf{0.0135} / -- \\
      & vs.\ SHINE-MQA & Doc.\ clust. & $+4.51$ [$+2.85$, $+6.15$] & \textbf{0.0001} / -- & $+2.83$ [$+0.93$, $+4.73$] & \textbf{0.0042} / -- \\
    \bottomrule
  \end{tabular}
  \par\vspace{3pt}
  \begin{minipage}{0.94\textwidth}
    \scriptsize Note: Doc.\ clust.\ resamples documents and Q-paired resamples questions, with 10{,}000 resamples each. Bold marks Holm-adjusted $p{<}0.05$, or unadjusted $p{<}0.05$ in the average rows.
  \end{minipage}
\end{table}

\begin{figure}[htbp]
  \centering
  \includegraphics[width=0.76\textwidth]{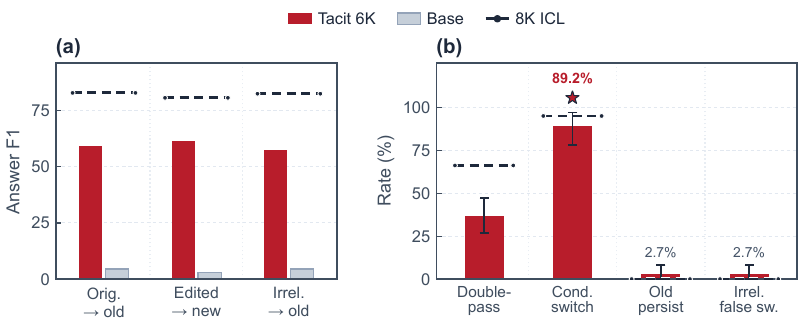}
  \caption{Counterfactual substitution of a single fact, with (a) answer F1 for each edit and (b) the rates of double passes, switches, retained old values, and false switches with 95\% confidence intervals.}
  \label{fig:counterfactual}
\end{figure}

\paragraph{Counterfactual Fact Substitution.}
To test whether the compiled adapters follow the facts in the document and not the closed-book prior of the host model, we selected, blind to model predictions, 89 public documents that each contain a single date, year, or integer as the answer to a question, including 76 from CUAD, 6 from COVID-QA, 4 from Quoref, and 3 from NQ. For each document, we created an edited version that replaces the fact with a value of equal length and a control version with an irrelevant edit of equal length (\cref{tab:counterfactual} and \cref{fig:counterfactual}). We find that \method{} answers both the original and the edited version correctly under exact match on 33 of the 89 documents, compared with none for the base model and 59 for 8K ICL. Among the 37 documents that \method{} answered correctly before the edit, it switches to the new fact on 33, keeps the old value on 1, and switches wrongly under the irrelevant edit on 1. Outside CUAD, it switches on 5 of the 6 such documents.

\begin{table}[htbp]
  \caption{Counterfactual substitution of a single fact in 89 public documents.}
  \label{tab:counterfactual}
  \centering
  \footnotesize
  \setlength{\tabcolsep}{3.2pt}
  \begin{tabularx}{0.94\textwidth}{L ccc cc cc}
    \toprule
    & \multicolumn{3}{c}{\textbf{Answer F1}} & \multicolumn{2}{c}{\textbf{All 89 Pairs (\%)}} & \multicolumn{2}{c}{\textbf{Cond.\ on Orig.\ Right (\%)}} \\
    \cmidrule(lr){2-4} \cmidrule(lr){5-6} \cmidrule(lr){7-8}
    Method & Orig. & Edited & Irrel. & Double-Pass & Net $\Delta$ [95\% CI] & Switch & Net $\Delta$ [95\% CI] \\
    \midrule
    Base & 4.49 & 3.00 & 4.49 & 0.0 (0/89) & 0.0 [0.0, 0.0] & 0.0 (0/1) & 0.0 [0.0, 0.0] \\
    8K ICL & 82.77 & 80.58 & 82.40 & 66.3 (59/89) & $+66.3$ [$+56.2$, $+76.4$] & 95.2 (59/62) & $+95.2$ [$+88.7$, $+100.0$] \\
    \rowcolor{oursrow}
    \methodbf{} & 59.17 & 61.60 & 57.46 & 37.1 (33/89) & $+40.4$ [$+30.3$, $+50.6$] & 89.2 (33/37) & $+86.5$ [$+75.7$, $+97.3$] \\
    \bottomrule
  \end{tabularx}
  \par\vspace{3pt}
  \begin{minipage}{0.94\textwidth}
    \scriptsize Note: Double-pass requires correct original and edited answers under exact match, and the conditional rates use the documents answered correctly before the edit (1 for Base, 62 for 8K ICL, and 37 for \method{}).
  \end{minipage}
\end{table}

\section{Baseline Details}
\label{app:baselines}

\paragraph{Released D2L.}
We use the released Gemma-2-2B-it checkpoint at step 20{,}000 \citep{charakorn2026doc}. Each chunk yields a rank-8 adapter, and the chunk adapters are concatenated with one shared rank-8 adapter, which gives rank $8(n+1)$ for a document with $n$ chunks (24 for \cref{fig:example} and up to 72 on LongBench).

\begin{figure}[htbp]
  \centering
  \includegraphics[width=0.76\textwidth]{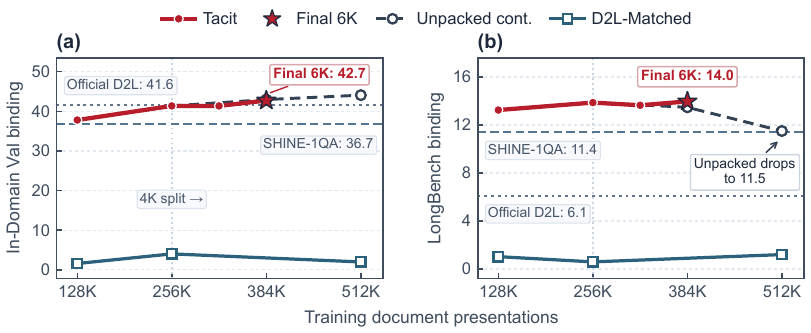}
  \caption{Binding across training document presentations on Gemma-2-2B, with the released D2L and SHINE-1QA as horizontal lines and a star for the final \method{}.}
  \label{fig:data_scaling}
\end{figure}

\paragraph{D2L-Matched and Scaling Diagnostics.}
D2L-Matched trains the hypernetwork architecture of the official D2L release with cosine decay on our first-phase pool, which contains 181{,}047 unique documents, 771{,}253 unique question--answer pairs, and 135.0M unique raw document tokens. The 4-bit NormalFloat (NF4) option of the official release applies only to its frozen encoder, while our trainable hypernetwork runs in full precision. \Cref{fig:data_scaling} compares the binding of \method{} and D2L-Matched across matched numbers of document presentations. To understand why D2L-Matched binds weakly with 181K training documents, we ran the diagnostics in \cref{tab:d2l_diagnostic}. Trained from scratch on 32 documents, the pipeline fits them after 64 updates (92.05 F1 and 5.31 binding), which rules out an implementation failure. Across 64K to 512K presentations on the full pool, which take 49.4 H800 GPU-hours up to 256K and 93.8 GPU-hours up to 512K, the mean cosine between the adapters of different documents stays between 0.966 and 0.992, which indicates that the adapters collapse to a nearly constant one. Training up to 512K presentations raises the binding on seen training documents while it lowers the In-Domain Val accuracy. Replacing the objective with cross-entropy on the hard answers of the teacher at three learning rates up to 256K presentations shows the same behavior, with a mean donor cosine between 0.953 and 1.000, an In-Domain Val binding between $-$0.05 and 8.42, and a LongBench binding between $-$0.35 and 1.93.

This behavior is consistent with prior evidence that one-shot hypernetworks depend on millions of training contexts, about 3.2M for D2L \citep{charakorn2026doc} and 9.67M passages over 10.3K to 39.1K GPU-hours for CLIK, and that their accuracy drops sharply on smaller corpora \citep{zhong2026clik}. It has also been shown that feeding a prior adapter back into a hypernetwork fails, since flattened weight matrices lack a canonical meaning that a generator could interpret \citep{zhong2026clik}. In comparison, \method{} does not need to interpret raw weights, since it runs the forward pass of the adapted host model directly, and it writes only into the content $B$ of the down-projection.

\begin{table}[htbp]
  \caption{Diagnostics of D2L-Matched on the 181K-document pool, where Seen Train evaluates 200 training documents.}
  \label{tab:d2l_diagnostic}
  \centering
  \footnotesize
  \setlength{\tabcolsep}{2.8pt}
  \begin{tabularx}{0.94\textwidth}{l r *{8}{Y}}
    \toprule
    & & \multicolumn{2}{c}{Seen Train} & \multicolumn{2}{c}{In-Dom.\ Val} & \multicolumn{2}{c}{LongBench} & LoRA & Donor \\
    \cmidrule(lr){3-4} \cmidrule(lr){5-6} \cmidrule(lr){7-8}
    Variant & Pres. & F1 & Bind & F1 & Bind & F1 & Bind & Norm & Cos. \\
    \midrule
    KL (main) & 64K & 26.22 & $-$1.08 & 31.68 & $-$0.08 & 15.59 & $-$0.53 & 9.94 & 0.992 \\
    KL (main) & 128K & 27.25 & 2.79 & 31.39 & 1.59 & 16.15 & 1.03 & 14.49 & 0.985 \\
    KL (main) & 256K & 28.11 & 5.60 & 31.22 & 4.02 & 13.67 & 0.59 & 18.79 & 0.968 \\
    KL (main) & 512K & 33.08 & 12.12 & 26.63 & 1.98 & 14.19 & 1.20 & 19.89 & 0.966 \\
    \midrule
    Hard CE, LR $1.2{\times}10^{-5}$ & 128K & 30.18 & 6.40 & 32.78 & 5.91 & 12.89 & 0.13 & 4.25 & 0.960 \\
    Hard CE, LR $4.0{\times}10^{-5}$ & 128K & 26.30 & $-$1.38 & 32.16 & 1.93 & 14.95 & 1.93 & 14.44 & 0.979 \\
    Hard CE, LR $1.2{\times}10^{-4}$ & 128K & 27.97 & $-$0.47 & 27.95 & 0.03 & 15.22 & $-$0.28 & 47.41 & 1.000 \\
    \midrule
    Hard CE, LR $1.2{\times}10^{-5}$ & 256K & 31.17 & 9.77 & 34.89 & 8.42 & 13.79 & 1.52 & 5.51 & 0.953 \\
    Hard CE, LR $4.0{\times}10^{-5}$ & 256K & 27.05 & 3.16 & 26.00 & 3.40 & 13.10 & $-$0.35 & 18.16 & 0.973 \\
    Hard CE, LR $1.2{\times}10^{-4}$ & 256K & 26.36 & 0.17 & 18.08 & $-$0.05 & 13.52 & 0.11 & 53.76 & 1.000 \\
    \bottomrule
  \end{tabularx}
\end{table}

\paragraph{SHINE-1QA and SHINE-MQA.}
We evaluated the released SHINE checkpoints \citep{shine2026} on their native Qwen3-8B host model with thinking disabled and greedy decoding, using the same questions, donors, and scoring as in the main comparison. In \cref{tab:cost}, we measured the deployment cost of SHINE with its official Qwen3-8B checkpoint and report it in Panel~B.

\paragraph{In-Context Learning (ICL).}
We use a window of 8{,}192 tokens that contains the prompt, the document, the question, and the tokens reserved for the answer, and for documents that exceed the window, we keep prefix and suffix segments of equal length and drop the middle. This window equals the context limit of Gemma-2-2B, and we use the same window on Qwen3-8B.

\paragraph{Test-Time Training without Meta-Learning.}
This baseline fits a new rank-128 LoRA on all 26 down-projections with Adam, uniform token weights, a fixed random $A$, and $B$ initialized at zero, and we selected the number of steps and the learning rate on the validation split. \Cref{sec:mechanism} reports its scores with exact gradients and with pseudo-gradients.

\begin{figure}[htbp]
  \centering
  \includegraphics[width=0.78\textwidth]{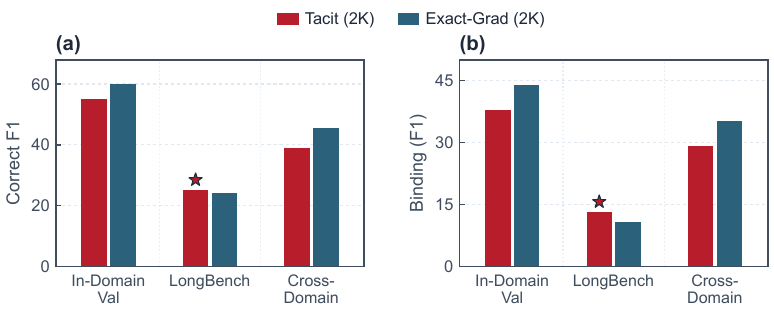}
  \caption{\method{} and Exact-Grad after 2K steps on the three public panels in (a) F1 and (b) binding.}
  \label{fig:exact2k}
\end{figure}

\paragraph{Exact-Gradient Comparison Across Public Panels.}
To compare \method{} with PERK-style exact-gradient meta-learning beyond In-Domain Val, we evaluated the 2K-step models of Exact-Grad and \method{} on Gemma-2-2B across the three public panels (\cref{fig:exact2k}). We find that Exact-Grad leads on the in-domain and cross-domain benchmarks, whose documents are shorter, while \method{} already outperforms Exact-Grad on LongBench in both F1 and binding at the same 2K-step budget without automatic differentiation at test time.

\section{Sequential Multi-Document Writing}
\label{app:multidoc}

Let $B_{\mathrm{old}}$ be the accumulated content before a new document is written. We keep its offset from the shared initialization under the final key, as $\bigl(B_{\mathrm{old}}-B^{(0)}\bigr)A^{(K)}$. The new document starts at $B_{\mathrm{new}}^{(0)}=B^{(0)}$ with zero Adam moments and follows the standard key schedule. At step $k$, the active adapter in layer $\ell$ is
\begin{equation}
  \Delta W_\ell^{(k-1)}
  =\bigl(B_{\mathrm{old},\ell}-B_\ell^{(0)}\bigr)A_\ell^{(K)}
    +B_{\mathrm{new},\ell}^{(k-1)}A_\ell^{(k-1)}.
  \label{eq:sequential_read}
\end{equation}
Only $B_{\mathrm{new}}$ is updated during the $K{=}4$ steps. After the final update, both terms share $A^{(K)}$, so the accumulated memory merges into one fixed-rank matrix:
\begin{equation}
  B_{\mathrm{old}}\leftarrow
  B_{\mathrm{old}}+B_{\mathrm{new}}^{(K)}-B^{(0)}.
  \label{eq:sequential_merge}
\end{equation}
Questions are answered with $B_{\mathrm{old}}A^{(K)}$. For $N{=}1$, the initial $B_{\mathrm{old}}$ equals $B^{(0)}$, and the rule reduces to the compilation of a single document.

\begin{figure}[htbp]
  \centering
  \includegraphics[width=0.78\textwidth]{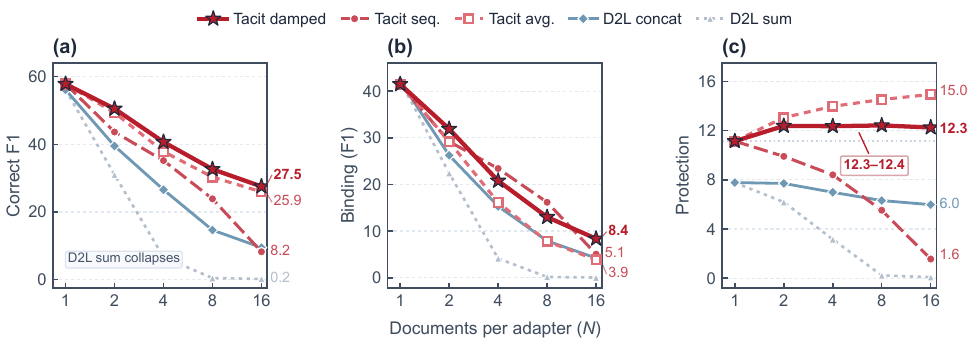}
  \caption{Multi-document writing for $N$ from 1 to 16 documents, with (a) correct F1, (b) binding, and (c) protection.}
  \label{fig:multidoc}
\end{figure}

We compared unscaled sequential writing, sequential writing with RMS damping, averaging of independently compiled adapters, and two strategies for D2L on 656 public In-Domain Val documents (\cref{tab:multidoc}, \cref{tab:multidoc_full}, and \cref{fig:multidoc}). We find that summing independent D2L adapters collapses by $N{=}4$, and that concatenating all raw texts before D2L compilation, which keeps the full text and grows the rank, still trails \method{} at every $N$. Unscaled sequential \method{} retains strong binding up to $N{=}4$ in one fixed state of 15.3\,MB, yet the repeated additive updates inflate the norm of the memory by $N{=}8$, which lowers protection to 5.53 and F1 below that of independent averaging. Averaging keeps protection, largely because it shrinks the updates back toward the closed-book host model, but its binding is weak.

\begin{figure}[htbp]
  \centering
  \includegraphics[width=0.76\textwidth]{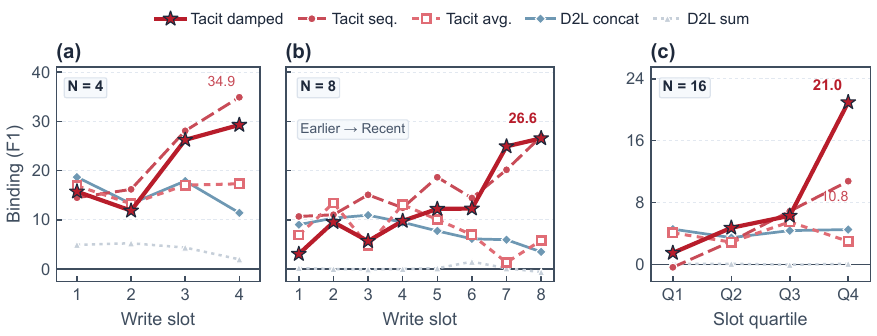}
  \caption{Binding by write position for (a) 4, (b) 8, and (c) 16 documents.}
  \label{fig:multidoc_pos}
\end{figure}

To keep the norm of the memory bounded, we merge the increment $\delta_j=B_j^{(K)}-B^{(0)}$ of each new document $j$ with RMS damping around $B^{(0)}$, without retraining the frozen compiler, as
\begin{equation}
  \Delta_1 = \delta_1,
  \qquad
  \Delta_j = \alpha\,\Delta_{j-1} + \sqrt{1 - \alpha^2}\,\delta_j \;\;(j \ge 2),
  \qquad
  B_{\mathrm{old}} = B^{(0)} + \Delta_j,
  \label{eq:damped_merge}
\end{equation}
where $\alpha{=}0.80$ and the input scale is $\sqrt{1-\alpha^2}{=}0.60$. We chose $\alpha$ on training documents and not on the evaluation documents. From $N{=}2$ to $N{=}16$, RMS damping keeps the ratio between the norm of the final increment and that of a single document between 0.989 and 0.998, achieves the highest correct F1 among the forward-only methods at every $N$, achieves higher binding than averaging at every $N$, and keeps protection between 12.26 and 12.43 (\cref{tab:multidoc_full} and \cref{fig:multidoc}). In comparison, plain exponential decay without the factor $\sqrt{1-\alpha^2}$ lets the norm grow by a factor of 1.16 to 1.52 and lowers F1 and protection at $N{=}8$ to 24.73 and 9.88 at $\alpha{=}0.75$ and to 22.51 and 10.50 at $\alpha{=}0.60$. The binding by write position in \cref{fig:multidoc_pos} reflects both the bounded rank and the exponential weighting of recent documents, where RMS damping nearly doubles the binding of the latest quartile over unscaled sequential writing at $N{=}16$ and keeps the binding of the first quartile positive on average, while the two earliest individual slots still fall below zero.

\begin{table}[htbp]
  \caption{All metrics of multi-document writing on 656 In-Domain Val documents.}
  \label{tab:multidoc_full}
  \centering
  \footnotesize
  \renewcommand{\arraystretch}{0.86}
  \setlength{\tabcolsep}{5.0pt}
  \begin{tabularx}{0.94\textwidth}{l r *{4}{Y}}
    \toprule
    Method & $N$ & F1 & Mis. & Bind & Prot \\
    \midrule
    \multirow{5}{*}{\methodbf{} damped ($\alpha{=}0.80$)} & 1 & \textbf{57.83} & 16.35 & 41.48 & 11.15 \\
    & 2 & \textbf{50.51} & 18.62 & \textbf{31.89} & 12.39 \\
    & 4 & \textbf{40.68} & 19.90 & 20.78 & 12.37 \\
    & 8 & \textbf{32.63} & 19.62 & 13.01 & 12.43 \\
    & 16 & \textbf{27.53} & 19.16 & \textbf{8.37} & 12.26 \\
    \addlinespace[2pt]
    \multirow{5}{*}{\methodbf{} seq.} & 1 & \textbf{57.83} & 16.35 & 41.48 & 11.15 \\
    & 2 & 43.63 & 14.45 & 29.19 & 9.91 \\
    & 4 & 35.19 & 11.77 & \textbf{23.41} & 8.41 \\
    & 8 & 23.87 & 7.69 & \textbf{16.18} & 5.53 \\
    & 16 & 8.22 & 3.17 & 5.06 & 1.56 \\
    \addlinespace[2pt]
    \multirow{5}{*}{\methodbf{} avg.} & 1 & \textbf{57.83} & 16.35 & 41.48 & 11.15 \\
    & 2 & 49.32 & 20.14 & 29.18 & \textbf{13.07} \\
    & 4 & 37.85 & 21.72 & 16.13 & \textbf{13.99} \\
    & 8 & 30.30 & 22.50 & 7.80 & \textbf{14.54} \\
    & 16 & 25.95 & 22.09 & 3.86 & \textbf{14.95} \\
    \addlinespace[2pt]
    \multirow{5}{*}{D2L sum} & 1 & 56.12 & 13.96 & \textbf{42.16} & 7.78 \\
    & 2 & 31.02 & 8.59 & 22.43 & 6.19 \\
    & 4 & 6.64 & 2.51 & 4.13 & 3.16 \\
    & 8 & 0.46 & 0.28 & 0.18 & 0.23 \\
    & 16 & 0.19 & 0.15 & 0.04 & 0.08 \\
    \addlinespace[2pt]
    \multirow{5}{*}{D2L concat} & 1 & 56.12 & 13.96 & \textbf{42.16} & 7.78 \\
    & 2 & 39.51 & 13.27 & 26.24 & 7.71 \\
    & 4 & 26.57 & 11.26 & 15.31 & 6.99 \\
    & 8 & 14.64 & 6.75 & 7.90 & 6.32 \\
    & 16 & 9.47 & 5.25 & 4.22 & 5.98 \\
    \addlinespace[2pt]
    \multirow{5}{*}{Exact-Grad seq.$^{\mathsection}$} & 1 & 60.18 & 16.07 & 44.10 & 10.92 \\
    & 2 & 52.09 & 17.40 & 34.69 & 10.59 \\
    & 4 & 45.68 & 18.02 & 27.66 & 10.16 \\
    & 8 & 38.46 & 16.63 & 21.83 & 9.17 \\
    & 16 & 29.47 & 12.45 & 17.02 & 7.86 \\
    \bottomrule
  \end{tabularx}
\end{table}

\section{Comparison with Query-Conditioned Compilation}
\label{app:cache2lora}

Cache2LoRA \citep{fang2026cache2lora} stores a frozen key--value cache of the document and generates an adapter for each question, so its storage grows linearly with document length. On Gemma-2-2B, with 26 layers, 4 key--value heads, a head dimension of 256, and bfloat16 values, a full key--value cache requires $2\times 26\times 4\times 256\times 2 \approx 104$\,KiB per token, or about 3.5\,GB for a document of 32K tokens, compared with a constant \textbf{15.3\,MB} for the rank-128 content matrix $B$ of \method{}.

\section{Mechanistic Analysis: Whitening Theory and Diagnostics}
\label{app:geometry}

\subsection{Variational and Spectral Analysis of Damped Whitening}
\label{app:whitening_theory}

To explain why damped coordinate whitening improves downstream accuracy while reducing alignment with exact gradients, we analyze the pre-Adam linear write operator of \cref{eq:whiten} at a fixed layer $\ell$ and inner step $k$, suppressing indices $\ell,k$. Let $a_t\in\mathbb{R}^r$, $\hat g_t\in\mathbb{R}^d$, and $w_t>0$ denote the key-space address, layer pseudo-error, and positive softplus token weight at prediction position $t\in\{1,\dots,N\}$. Recall from \cref{eq:pseudo,eq:whiten} that
\begin{equation}
  \pg = \frac{1}{N}\sum_{t=1}^{N} w_t\,\hat g_t a_t^{\top},
  \qquad
  C = \sum_{t=1}^{N} w_t\,a_t a_t^{\top},
  \qquad
  \widetilde C = \frac{r}{\operatorname{tr}(C)+\epsilon}\,C,
  \label{eq:theory_gram}
\end{equation}
with $\epsilon = 10^{-6}$ and FP32 symmetrization $(C+C^\top)/2$. With positive normalization scalar $s = \sqrt{r / (\operatorname{tr}(C)+\epsilon)}$, define the weighted address matrix $X\in\mathbb{R}^{r\times N}$ and scaled error matrix $E\in\mathbb{R}^{d\times N}$ with columns
\begin{equation}
  x_t = s\sqrt{w_t}\,a_t,
  \qquad
  e_t = \frac{\sqrt{w_t}}{Ns}\,\hat g_t,
  \qquad t = 1,\dots,N.
  \label{eq:theory_XE}
\end{equation}
Direct multiplication yields the exact identities $XX^\top = \widetilde C$ and $EX^\top = \pg$, including the $\epsilon$ term. Moreover, the squared readback residual expands as
\begin{equation}
  \|GX - E\|_F^2 = s^2\sum_{t=1}^{N} w_t \left\|G a_t - c\,\hat g_t\right\|_2^2,
  \qquad
  c = \frac{\operatorname{tr}(C)+\epsilon}{Nr} > 0,
  \label{eq:theory_readback_weighted}
\end{equation}
measuring the token-weighted squared mismatch between the update evaluated at each address $a_t$ and the scaled target error $c\,\hat g_t$, where the positive document-level scalar $c$ sets the common target scale across all tokens within that layer and step.

\begin{proposition}[Variational optimality of damped whitening]
  \label{prop:whiten_var}
  For every $\gamma \ge 0$, the damped whitening update $G_{\mathrm w}(\gamma) = (1+\gamma)\,\pg\,(I_r + \gamma\widetilde C)^{-1}$ in \cref{eq:whiten} is the unique minimizer over $G\in\mathbb{R}^{d\times r}$ of the strictly convex objective
  \begin{equation}
    f_\gamma(G) = \|G - \pg\|_F^2 + \gamma\,\|GX - E\|_F^2.
    \label{eq:whiten_obj}
  \end{equation}
\end{proposition}
\begin{proof}
  Since $\widetilde C = XX^\top \succeq 0$ and $\gamma \ge 0$, the matrix $I_r + \gamma\widetilde C$ is symmetric positive definite, making $f_\gamma$ strictly convex in $G$. Differentiating with respect to $G$ gives
  \[
    \nabla_G f_\gamma(G) = 2(G - \pg) + 2\gamma(GX - E)X^\top = 2\big[G(I_r + \gamma XX^\top) - \pg - \gamma EX^\top\big].
  \]
  Setting $\nabla_G f_\gamma(G) = 0$ and substituting $XX^\top = \widetilde C$ and $EX^\top = \pg$ yields $G(I_r + \gamma\widetilde C) = (1+\gamma)\pg$, whose unique solution is $G_{\mathrm w}(\gamma) = (1+\gamma)\,\pg\,(I_r + \gamma\widetilde C)^{-1}$.
\end{proof}

\Cref{prop:whiten_var} accounts for both the learned strength $\gamma$ and the $(1+\gamma)$ prefactor in \cref{eq:whiten}. As $\gamma$ varies from $0$ to $\infty$, $G_{\mathrm w}(\gamma)$ interpolates smoothly between the raw outer-product write $G_{\mathrm w}(0) = \pg$ and the minimum-norm least-squares associative write $\lim_{\gamma\to\infty} G_{\mathrm w}(\gamma) = E X^{+}$, where $X^{+}$ is the Moore--Penrose pseudoinverse, while leaving isotropic addresses ($C = tI_r$, $t > 0$) invariant when $\epsilon = 0$ (and up to the $10^{-6}$ trace offset in practice). Omitting the $(1+\gamma)$ factor would instead shrink the update toward zero as $\gamma$ grows.

\begin{proposition}[Spectral monotonicity of local readback error]
  \label{prop:readback_mono}
  Let $Q = X^\top X \in \mathbb{R}^{N\times N}$ have eigendecomposition $Q = V\Lambda V^\top$, where $V = [v_1,\dots,v_N]$ is orthogonal and $\Lambda = \operatorname{diag}(\lambda_1,\dots,\lambda_N)$ satisfies $\lambda_i \ge 0$ and $\sum_{i=1}^{N}\lambda_i = \operatorname{tr}(\widetilde C) < r$. Define the pre-Adam local readback error $\mathcal{E}(\gamma) = \|E - G_{\mathrm w}(\gamma)X\|_F^2$. Then for all $\gamma \ge 0$,
  \begin{equation}
    \mathcal{E}(\gamma) = \sum_{i=1}^{N} \left(\frac{1-\lambda_i}{1+\gamma\lambda_i}\right)^2 \|E v_i\|_2^2,
    \qquad
    \frac{\mathrm{d}\mathcal{E}(\gamma)}{\mathrm{d}\gamma} = -2\sum_{i=1}^{N} \frac{\lambda_i(1-\lambda_i)^2}{(1+\gamma\lambda_i)^3}\|E v_i\|_2^2 \le 0.
    \label{eq:readback_spec}
  \end{equation}
  In particular, $\mathcal{E}(\gamma)$ is monotonically non-increasing in $\gamma$, strictly decreasing whenever an active mode has $\lambda_i \notin \{0,1\}$ and $E v_i \neq 0$, and converges as $\gamma\to\infty$ to the irreducible nullspace residual $\|E P_{\ker(X)}\|_F^2 = \sum_{i:\,\lambda_i=0}\|E v_i\|_2^2$.
\end{proposition}
\begin{proof}
  Because $(I_r + \gamma XX^\top)X = X(I_N + \gamma X^\top X) = X(I_N + \gamma Q)$ and both factors are positive definite for $\gamma \ge 0$, multiplying on the left by $(I_r + \gamma\widetilde C)^{-1}$ and on the right by $(I_N + \gamma Q)^{-1}$ gives $(I_r + \gamma\widetilde C)^{-1}X = X(I_N + \gamma Q)^{-1}$. Substituting $\pg = EX^\top$ and $X^\top X = Q$,
  \[
    G_{\mathrm w}(\gamma)X = (1+\gamma)EX^\top(I_r + \gamma\widetilde C)^{-1}X = (1+\gamma)EQ(I_N + \gamma Q)^{-1}.
  \]
  Subtracting from $E$ cancels the $\gamma Q$ terms in the numerator:
  \[
    E - G_{\mathrm w}(\gamma)X = E\big[(I_N + \gamma Q) - (1+\gamma)Q\big](I_N + \gamma Q)^{-1} = E(I_N - Q)(I_N + \gamma Q)^{-1}.
  \]
  Right-unitary invariance of the Frobenius norm under $Q = V\Lambda V^\top$ yields the spectral sum in \cref{eq:readback_spec}, and differentiating termwise with respect to $\gamma$ gives $\mathrm{d}\mathcal{E}/\mathrm{d}\gamma \le 0$. As $\gamma\to\infty$, the factor $(1-\lambda_i)/(1+\gamma\lambda_i)$ vanishes for every $\lambda_i > 0$ and remains $1$ whenever $\lambda_i = 0$, giving the nullspace residual $\|E P_{\ker(X)}\|_F^2$.
\end{proof}

\paragraph{Implications and Scope.}
\Cref{prop:whiten_var,prop:readback_mono} tie together three empirical findings reported below. First, because $\sum_i \lambda_i \approx r$, strongly correlated key-space addresses concentrate the trace in a few dominant modes with $\lambda_i \gg 1$. At $\gamma = 0$, those modes incur quadratic error multipliers $(\lambda_i - 1)^2$, driving the $+5.82$-nat single-step overshoot in \cref{tab:mech_validation}A, whereas $\gamma > 0$ suppresses dominant modes via the spectral filter $h_\gamma(\lambda) = (1+\gamma)/(1+\gamma\lambda) < 1$ while amplifying under-represented tail modes with $0 < \lambda < 1$. Second, because $h_\gamma(\lambda)$ strongly reweights the components of $\pg$ along the eigenvectors of $\widetilde C$, improving local memory-writing fidelity rotates $G_{\mathrm w}$ away from the unpreconditioned direction and need not increase alignment with the exact gradient, which shows that gradient fidelity and the fidelity of the memory write are distinct objectives, in line with the lower cosines in \cref{fig:whiten_cond} and \cref{tab:mech_validation}A. Third, whenever $N > r$, at least $N - r$ eigenvalues vanish and leave the irreducible residual $\|E P_{\ker(X)}\|_F^2$, reflecting the fixed-rank capacity limit observed in multi-document writing and on long documents. We analyze only the pre-Adam linear write at fixed addresses, while full compilation further couples $G_{\mathrm w}$ with Adam moment normalization, learned signed step sizes, and the switching of keys across passes, and we measure their effects on question answering next.

\subsection{Empirical Diagnostics}
\label{app:empirical_diag}

\begin{figure}[htbp]
  \centering
  \includegraphics[width=0.76\textwidth]{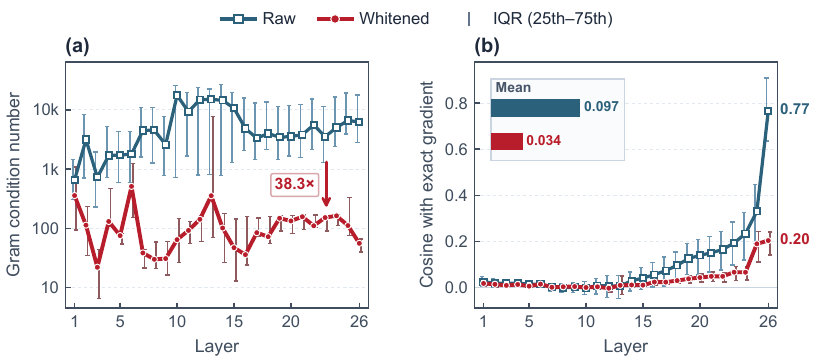}
  \caption{Whitening diagnostics by layer on Gemma-2-2B.}
  \label{fig:whiten_cond}
\end{figure}

\paragraph{Whitening Geometry.}
We measured the conditioning of the Gram matrix in key space and the cosine similarity with the exact gradient on 64 public In-Domain Val documents with the final \method{} compiler on Gemma-2-2B, which gives $26\times 4 = 104$ layer--step pairs and 6{,}656 observations (\cref{fig:whiten_cond}). Across the 4{,}007 observations with a finite condition number, damped whitening reduces the median condition number from 3{,}841.4 to 101.4, a paired median reduction of $38.3\times$, and increases the median effective rank, measured by entropy, from 3.14 to 88.38. Across all 6{,}656 observations, the mean cosine similarity with the exact gradient of the document prediction loss decreases from 0.097 to 0.034, and it decreases in 80 of the 104 layer--step pairs. Whitening, therefore, preconditions the correlated addresses in key space and does not align the update with the exact gradient.

\begin{figure}[htbp]
  \centering
  \includegraphics[width=0.76\textwidth]{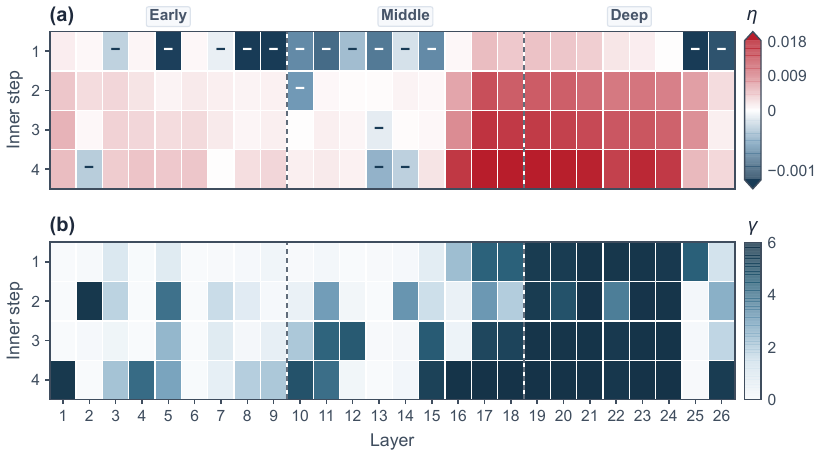}
  \caption{Meta-learned step sizes and whitening strengths by layer and inner step, where the color scale of (a) spans the 2.5th to 97.5th percentiles.}
  \label{fig:learned_params}
\end{figure}

\paragraph{Learned Step Sizes and Whitening Strengths.}
\Cref{fig:learned_params} and \cref{tab:learned_params} summarize the meta-learned signed step sizes $\eta_{\ell,k}$ and whitening strengths $\gamma_{\ell,k}=6\sigma(\phi_{\ell,k})$ across all 26 layers and 4 inner steps, where we observe that both quantities are larger in deeper layers and later inner steps. The mean of $\eta$ rises from $0.0018$ in layers 1 to 9 to $0.0091$ in layers 19 to 26, and from $0.0007$ at $k{=}1$ to $0.0075$ at $k{=}4$, while 17.3\% of the layer--step pairs have a negative step size. The mean of $\gamma$ also grows from $1.16$ in the early layers to $4.84$ in the deep layers.

\begin{table}[htbp]
  \caption{Meta-learned step sizes and whitening strengths by depth band.}
  \label{tab:learned_params}
  \centering
  \footnotesize
  \setlength{\tabcolsep}{5.0pt}
  \begin{tabularx}{0.94\textwidth}{L *{4}{Y}}
    \toprule
    Layer band & Mean $\eta$ & Min / Max $\eta$ & Neg.\ $\eta$ & Mean $\gamma$ \\
    \midrule
    Early (1--9) & 0.0018 & $-$0.0013 / 0.0055 & 16.7\% & 1.16 \\
    Middle (10--18) & 0.0040 & $-$0.0009 / 0.0193 & 27.8\% & 2.43 \\
    Deep (19--26) & 0.0091 & $-$0.0013 / 0.0186 & 6.2\% & 4.84 \\
    All layers (1--26) & 0.0048 & $-$0.0013 / 0.0193 & 17.3\% & 2.73 \\
    \bottomrule
  \end{tabularx}
\end{table}

\begin{figure}[htbp]
  \centering
  \includegraphics[width=0.76\textwidth]{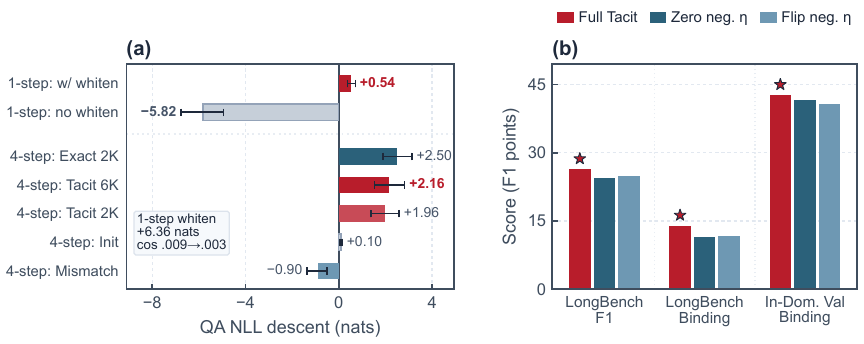}
  \caption{Mechanistic validation on Gemma-2-2B, with (a) the decrease in answer NLL and (b) the effect of changing the 18 negative step sizes.}
  \label{fig:mech_ev}
\end{figure}

\paragraph{Downstream QA Loss Descent and Negative-Step Interventions.}
To connect the preconditioning in key space to question answering, we measured the negative log-likelihood (NLL) of the answers and the cosine with $-\nabla_B\mathcal{L}_{\mathrm{QA}}$ under the final keys $A^{(4)}$ on 64 public In-Domain Val documents with 141 questions, while compilation never sees the questions (\cref{tab:mech_validation} and \cref{fig:mech_ev}). Starting from the same state, Adam moments, and step sizes of the final compiler, we find that whitening lowers the cosine with the question-answering gradient slightly, yet it turns a single step that raises the NLL by 5.82 nats into a step that lowers it by 0.54 nats. Over four inner steps, \method{} lowers the NLL of matched questions by 2.16 nats while it raises that of mismatched questions by 0.90 nats, which is close to the 2K-step exact-gradient learner and far above an untrained writer. Finally, setting the 18 negative step sizes of the frozen compiler to zero or reversing their sign lowers accuracy on In-Domain Val and LongBench, which suggests that the negative step sizes contribute to accuracy.

\begin{table}[htbp]
  \caption{Mechanistic validation on Gemma-2-2B.}
  \label{tab:mech_validation}
  \centering
  \footnotesize
  \setlength{\tabcolsep}{3.2pt}
  \begin{tabularx}{0.94\textwidth}{l c Y Y Y}
    \toprule
    \multicolumn{5}{l}{\emph{A. Downstream QA NLL descent and local QA-gradient alignment (64 public documents)}} \\
    \cmidrule(lr){1-5}
    Condition & 1-Step NLL Descent & 4-Step NLL Descent & Adam QA Cos & Dir.\ QA Cos \\
    \midrule
    \method{} 6K, unwhitened step & $-5.824$ [$-6.755$, $-4.948$] & -- & 0.0091 & 0.0176 \\
    \rowcolor{oursrow}
    \method{} 6K, whitened (matched) & $+0.540$ [$+0.384$, $+0.707$] & $+2.161$ & 0.0031 & 0.0055 \\
    \method{} 6K, whitened (mismatched) & $-0.225$ & $-0.899$ & 0.0000 & 0.0010 \\
    \method{} 2K / Exact-Grad 2K (matched) & $+0.491$ / $+0.626$ & $+1.963$ / $+2.502$ & 0.0035 / 0.0119 & 0.0061 / 0.0198 \\
    Untrained reinitialized writer & $+0.024$ & $+0.095$ & 0.0059 & 0.0065 \\
    \midrule
    \multicolumn{5}{l}{\emph{B. Causal intervention on the 18 negative step sizes of frozen 6K \method{}}} \\
    \cmidrule(lr){1-5}
    Intervention & In-Dom.\ Val F1 & In-Dom.\ Val Bind & LongBench F1 & LongBench Bind \\
    \midrule
    \rowcolor{oursrow}
    Full frozen 6K \method{} & \textbf{58.97} & \textbf{42.71} & \textbf{26.39} & \textbf{13.96} \\
    Zero 18 negative $\eta_{\ell,k}$ & 58.46 ($-0.51$) & 41.61 ($-1.10$) & 24.51 ($-1.89$) & 11.51 ($-2.45$) \\
    Flip 18 negative $\eta_{\ell,k}$ positive & 57.78 ($-1.19$) & 40.73 ($-1.97$) & 24.79 ($-1.60$) & 11.73 ($-2.23$) \\
    \bottomrule
  \end{tabularx}
  \par\vspace{3pt}
  \begin{minipage}{0.94\textwidth}
    \scriptsize Note: Panel~A reports the decrease in answer NLL after one and four steps, where positive is better, and Panel~B changes the 18 negative step sizes of the frozen compiler without retraining.
  \end{minipage}
\end{table}

\begin{figure}[htbp]
  \centering
  \includegraphics[width=0.78\textwidth]{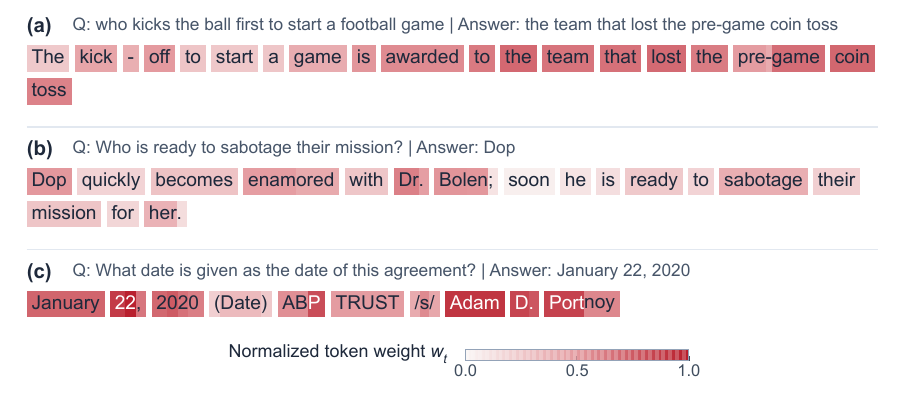}
  \caption{Final-step token weights on public excerpts, predicted without the question.}
  \label{fig:token_weights}
\end{figure}

\paragraph{Learned Token Weights.}
\Cref{fig:token_weights} shows the token weights $w_t$ at the final step, which the MLP predicts from the document text alone before any question is seen, where we observe that the MLP assigns the highest weights to dates, proper names, and clauses that contain facts, which later answer questions that the compiler has not seen.

\section{The Worked Example in \texorpdfstring{\Cref{fig:example}}{Figure 1}}
\label{app:example}

The HotpotQA document on \emph{Luther} spans 15{,}521 tokens, and the evidence sentence appears at tokens 9{,}274--9{,}293 in block 10. ICL with an 8K window drops tokens 4{,}054--11{,}469 and answers 2011. Given the whole document, D2L answers 2006 and SHINE-1QA answers 2008, while the closed-book base model answers 2019 and our final rank-128 \method{} answers 2010.

\paragraph{Additional Qualitative Examples and Failure Cases.}
\Cref{tab:qualitative} compares the predictions of each method on four further public examples from LongBench and Cross-Domain. On a NarrativeQA story of 36{,}199 tokens, 8K ICL drops the passage at tokens 10{,}721--10{,}733 that describes the event and fails, while \method{} streams all blocks and recovers the answer. \method{} also recovers the exact date of a contract in CUAD and the name of a biomedical surveillance network in COVID-QA. On a multi-hop question in HotpotQA that links dates across entities, fixed-rank compilation can still confuse related years where ICL with the document in context succeeds.

\begin{table}[htbp]
  \caption{Qualitative examples, with a multi-hop failure in the bottom row.}
  \label{tab:qualitative}
  \centering
  \footnotesize
  \setlength{\tabcolsep}{3.8pt}
  \begin{tabularx}{0.94\textwidth}{>{\raggedright\arraybackslash}p{3.5cm} *{6}{L}}
    \toprule
    Source \& Question & Gold & Base & 8K ICL & D2L & SHINE-1QA & \methodbf{} \\
    \midrule
    CUAD: Effective date of agreement? & Nov.\ 15, 2012 & Not stated & Nov.\ 15, 2012 & Upon execution & 30 Sep.\ 2013 & \textbf{Nov.\ 15, 2012} \\
    NarrativeQA (36K tok): Who does Rodgers fight at camp? & The Hans & The Pack & The Sinsings & \emph{(rep.\ ``yoke'')} & The Hanma Gang & \textbf{The Hans} \\
    COVID-QA: Network for French flu data? & R\'eseau Sentinelles & RSIR & R\'eseau Sentinelles & RespiNet & RespiFinder & \textbf{R\'eseau Sentinelles} \\
    HotpotQA: Founding year of Adam Johnson's club? & 1919 & 1992 & \textbf{1919} & \textbf{1919} & 1904 & 1970 \\
    \bottomrule
  \end{tabularx}
\end{table}

\paragraph{Prompt and Truncation Templates.}
Compilation feeds the raw document text in blocks of 1{,}024 tokens with a stride of 1{,}023, with a beginning-of-sequence (BOS) token on Gemma-2 and without one on Qwen3. For in-domain and cross-domain question answering, the closed-book, compiled-adapter, and protection queries share an identical prompt wrapper for each host model, with 162 fixed characters on Gemma-2 and 169 on Qwen3, where the latter includes an empty assistant prefix that disables thinking. On LongBench, the compiled-adapter queries on Gemma-2 use a wrapper of 124 characters. For 8K ICL on the in-domain and cross-domain benchmarks, the prompts reserve 256 tokens for generation and keep prefix and suffix slices of 3{,}968 tokens each when a document exceeds the window. On LongBench, the generation length depends on the task, with 128, 128, 64, and 32 tokens on NarrativeQA, Qasper, MultiFieldQA, and HotpotQA, respectively.

\section{Deployment Cost Measurement Protocol}
\label{app:cost}

\paragraph{Hardware and Inputs.}
We measured all deployment entries in \cref{tab:cost} and \cref{tab:cost_ext} on a single 80\,GB NVIDIA H800 GPU under BF16 autocast while keeping the explicit FP32 operations inside each method. The inputs are deterministic synthetic documents of 512 to 8{,}192 tokens, packs of two and four documents of 512 tokens, and long documents of up to 61{,}440 tokens that we measured in separate processes, with one fixed device for each set of measurements. At the shared length of 8{,}192 tokens, the long-document measurements match the base measurements within 3.7\% in latency and 0.03\,GiB in memory.

\paragraph{Timing, Memory, and State.}
We synchronized CUDA before and after compilation and report the median wall-clock latency across repeated runs, excluding model loading and warm-up. The latency of a single query covers greedy generation of up to 32 new tokens. We measured peak memory with NVML, which covers the full device residency including the model, the activations, and the optimizer buffers, together with the peak allocation reported by PyTorch. For the rank-128 compilers, the persistent payload is the per-document weights required to answer future queries. For \method{} and Exact-Grad with $r{=}128$ on Gemma-2-2B, the content $B$ occupies 7{,}667{,}712 bfloat16 elements (\textbf{15.34\,MB}), while the shared keys $A$ are stored once for all documents. The payload excludes the shared keys, the Adam moments, and the activations, and our implementation reports the footprint of the FP32 tensors $A$ and $B$ separately. Reloading the serialized BF16 states reproduces the greedy outputs with no change in F1 on 32 questions from eight public documents for Gemma-2-2B and on the same eight probe questions at each rank for Qwen3-8B.

\paragraph{Compilation Latency and Storage.}
\Cref{tab:cost_ext} reports every length on both host models. Since \method{} runs four forward passes, it compiles more slowly than one-shot hypernetworks, and its compilation time grows linearly with document length. In exchange, its peak memory, per-document state, and query latency stay flat up to 61{,}440 tokens on both Gemma-2-2B and Qwen3-8B. In comparison, SHINE-1QA reaches 75.47\,GiB at 60K tokens, which is 3.5 to 3.8 times the memory of \method{} on Qwen3-8B and close to the 80\,GB limit of the GPU, while D2L grows linearly with the number of chunks up to 8 chunks, a rank of 72, a state of 38.34\,MB, and 39.07\,GiB of memory. For query latency, \method{} stops after 4 tokens on Gemma-2-2B and after 2 tokens on Qwen3-8B, as does SHINE-1QA on long documents, while D2L stops after 4 tokens up to 16K tokens but reaches the cap of 32 generated tokens at 32K and 60K tokens, which raises its query time to nearly 800\,ms.

\begin{table}[htbp]
  \centering
  \caption{Extended deployment measurements on one H800 GPU, where a pack concatenates synthetic inputs into one compilation input.}
  \label{tab:cost_ext}
  \scriptsize
  \renewcommand{\arraystretch}{0.80}
  \setlength{\aboverulesep}{1.2pt}
  \setlength{\belowrulesep}{1.2pt}
  \setlength{\tabcolsep}{4.0pt}
  \begin{tabularx}{0.94\textwidth}{l *{6}{R}}
    \toprule
    Method & Docs & Tokens per doc & Encode (ms) & Query (ms) & NVML (GiB) & State (MB) \\
    \midrule
    \multirow{9}{*}{\methodbf{}, $K{=}4$} & 1 & 512 & 448.4 & 95.5 & 7.67 & 15.34 \\
    & 1 & 2{,}048 & 775.5 & 98.6 & 7.84 & 15.34 \\
    & 1 & 4{,}096 & 1{,}313.0 & 95.0 & 7.84 & 15.34 \\
    & 1 & 8{,}192 & 2{,}458.1 & 94.4 & 7.84 & 15.34 \\
    & 1 & 16{,}384$^\dagger$ & 4{,}735.6 & 95.4 & 7.84 & 15.34 \\
    & 1 & 32{,}768$^\dagger$ & 9{,}343.2 & 96.1 & 7.84 & 15.34 \\
    & 1 & 61{,}440$^\dagger$ & 17{,}411.3 & 95.2 & 7.84 & 15.34 \\
    & 2 & 512 & 449.2 & 93.8 & 7.84 & 15.34 \\
    & 4 & 512 & 782.6 & 93.9 & 7.84 & 15.34 \\
    \midrule
    \multirow{6}{*}{\methodbf{}, $K{=}1$} & 1 & 512 & 113.4 & 95.0 & 7.42 & 15.34 \\
    & 1 & 2{,}048 & 209.6 & 94.9 & 7.59 & 15.34 \\
    & 1 & 4{,}096 & 371.4 & 94.5 & 7.59 & 15.34 \\
    & 1 & 8{,}192 & 658.8 & 94.9 & 7.59 & 15.34 \\
    & 2 & 512 & 140.3 & 93.5 & 7.59 & 15.34 \\
    & 4 & 512 & 211.1 & 92.9 & 7.59 & 15.34 \\
    \midrule
    \multirow{6}{*}{\methodbf{}, $K{=}2$} & 1 & 512 & 210.6 & 117.8 & 7.67 & 15.34 \\
    & 1 & 2{,}048 & 388.1 & 125.6 & 7.71 & 15.34 \\
    & 1 & 4{,}096 & 682.9 & 116.5 & 7.71 & 15.34 \\
    & 1 & 8{,}192 & 1{,}258.9 & 118.0 & 7.71 & 15.34 \\
    & 2 & 512 & 240.2 & 138.7 & 7.70 & 15.34 \\
    & 4 & 512 & 406.6 & 124.0 & 7.71 & 15.34 \\
    \midrule
    \multirow{9}{*}{D2L} & 1 & 512 & 56.9 & 110.2 & 12.32 & -- \\
    & 1 & 2{,}048 & 107.7 & 102.8 & 14.16 & -- \\
    & 1 & 4{,}096 & 233.3 & 106.0 & 18.33 & -- \\
    & 1 & 8{,}192 & 406.5 & 106.6 & 18.33 & 9.59$^\dagger$ \\
    & 1 & 16{,}384$^\dagger$ & 973.1 & 107.5 & 29.63 & 14.38 \\
    & 1 & 32{,}768$^\dagger$ & 2{,}283.8 & 792.4$^\ddagger$ & 33.10 & 23.96 \\
    & 1 & 61{,}440$^\dagger$ & 4{,}624.0 & 797.9$^\ddagger$ & 39.07 & 38.34 \\
    & 2 & 512 & 61.2 & 104.3 & 12.32 & -- \\
    & 4 & 512 & 157.7 & 110.7 & 14.16 & -- \\
    \midrule
    \multirow{9}{*}{SHINE-1QA$^\star$} & 1 & 512 & 157.8 & 155.8 & 36.86 & 87.3 \\
    & 1 & 2{,}048 & 197.4 & 156.5 & 38.01 & 87.3 \\
    & 1 & 4{,}096 & 309.4 & 157.8 & 39.55 & 87.3 \\
    & 1 & 8{,}192 & 520.3 & 161.5 & 42.63 & 87.3 \\
    & 1 & 16{,}384$^\dagger$ & 1{,}083.7 & 168.5 & 48.94 & 87.3 \\
    & 1 & 32{,}768$^\dagger$ & 2{,}605.8 & 172.4 & 61.57 & 87.3 \\
    & 1 & 61{,}440$^\dagger$ & 6{,}358.9 & 196.3 & 75.47 & 87.3 \\
    & 2 & 512 & 136.7 & 163.5 & 37.32 & 87.3 \\
    & 4 & 512 & 216.1 & 155.2 & 38.02 & 87.3 \\
    \midrule
    \multirow{7}{*}{\methodbf{} 8B, $r{=}128$} & 1 & 512 & 428.1 & 72.5 & 19.01 & 37.75 \\
    & 1 & 2{,}048 & 1{,}216.6 & 79.0 & 19.73 & 37.75 \\
    & 1 & 4{,}096 & 1{,}895.0 & 69.8 & 19.73 & 37.75 \\
    & 1 & 8{,}192 & 3{,}330.1 & 67.4 & 19.73 & 37.75 \\
    & 1 & 16{,}384$^\dagger$ & 6{,}348.8 & 67.2 & 19.74 & 37.75 \\
    & 1 & 32{,}768$^\dagger$ & 12{,}396.3 & 68.3 & 19.76 & 37.75 \\
    & 1 & 61{,}440$^\dagger$ & 22{,}990.6 & 68.4 & 19.73 & 37.75 \\
    \midrule
    \multirow{7}{*}{\methodbf{} 8B, $r{=}256$} & 1 & 512 & 365.1 & 63.7 & 20.82 & 75.50 \\
    & 1 & 2{,}048 & 1{,}086.3 & 61.2 & 21.67 & 75.50 \\
    & 1 & 4{,}096 & 1{,}769.2 & 61.0 & 21.67 & 75.50 \\
    & 1 & 8{,}192 & 3{,}399.7 & 62.4 & 21.80 & 75.50 \\
    & 1 & 16{,}384$^\dagger$ & 6{,}530.1 & 63.1 & 21.81 & 75.50 \\
    & 1 & 32{,}768$^\dagger$ & 12{,}873.9 & 62.1 & 21.82 & 75.50 \\
    & 1 & 61{,}440$^\dagger$ & 23{,}752.4 & 62.5 & 21.79 & 75.50 \\
    \midrule
    \multirow{6}{*}{Exact-Grad, $K{=}4$} & 1 & 512 & 1{,}032.3 & 116.8 & 19.45 & 15.34 \\
    & 1 & 2{,}048 & 4{,}414.8 & 117.7 & 59.37 & 15.34 \\
    & 1 & 4{,}096 & OOM & -- & -- & -- \\
    & 1 & 8{,}192 & OOM & -- & -- & -- \\
    & 2 & 512 & 2{,}065.4 & 128.3 & 33.86 & 15.34 \\
    & 4 & 512 & 4{,}308.7 & 102.2 & 59.46 & 15.34 \\
    \midrule
    \multirow{9}{*}{Exact-Grad (chunked + ckpt)} & 1 & 512 & 656.0 & 114.1 & 8.86 & 15.34 \\
    & 1 & 2{,}048 & 1{,}889.6 & 116.9 & 9.98 & 15.34 \\
    & 1 & 4{,}096 & 3{,}320.4 & 96.6 & 9.98 & 15.34 \\
    & 1 & 8{,}192 & 5{,}847.8 & 96.3 & 9.99 & 15.34 \\
    & 1 & 16{,}384$^\dagger$ & 11{,}164.4 & 94.9 & 9.99 & 15.34 \\
    & 1 & 32{,}768$^\dagger$ & 21{,}993.8 & 96.3 & 10.00 & 15.34 \\
    & 1 & 61{,}440$^\dagger$ & 39{,}881.3 & 93.8 & 10.51 & 15.34 \\
    & 2 & 512 & 1{,}346.3 & 117.6 & 9.98 & 15.34 \\
    & 4 & 512 & 2{,}387.4 & 94.8 & 9.98 & 15.34 \\
    \bottomrule
  \end{tabularx}
  \par\vspace{3pt}
  \begin{minipage}{0.94\textwidth}
    \scriptsize Note: $^\dagger$Long documents measured in separate processes, up to 61{,}440 tokens. $^\ddagger$Reaches the cap of 32 generated tokens.
  \end{minipage}
\end{table}

\end{document}